%% file: templateArxiv.tex
\documentclass{article}

\usepackage{PRIMEarxiv}

\usepackage[utf8]{inputenc} % allow utf-8 input
\usepackage[T1]{fontenc}    % use 8-bit T1 fonts
\usepackage{hyperref}       % hyperlinks
\usepackage{url}            % simple URL typesetting
\usepackage{booktabs}       % professional-quality tables
\usepackage{amsfonts}       % blackboard math symbols
\usepackage{nicefrac}       % compact symbols for 1/2, etc.
\usepackage{microtype}      % microtypography
\usepackage{lipsum}
\usepackage{fancyhdr}       % header
\usepackage{graphicx}       % graphics
\graphicspath{{media/}}     % organize your images and other figures under media/ folder
\usepackage{amsmath}
\usepackage{algorithm}
\usepackage{algpseudocode}
\usepackage{tikz}
\usepackage{xcolor}
\usetikzlibrary{positioning}
\usetikzlibrary{shapes}
\usetikzlibrary{arrows.meta}
\usetikzlibrary{calc}
\usepackage[english]{babel}
\usepackage[LAE,T1]{fontenc}
\usepackage{booktabs}
\usepackage{natbib}
\title{SAHM: Semantic Arabic Hybrid Model for Optimized Query Expansion
}

\author{
  Azzah Allahim \\
  Department of Computer Science\\
  Jouf university \\
  Sakaka\\
  Saudi Arabia\\
  \texttt{akzallahim@ju.edu.sa} \\
  \And 
  Asma Cherif\\
  Department of Information Technology \\
  Faculty of Computing and\\ Information Technology\\
  King Abdulaziz University\\
  Jedda, Saudi Arabia\\
  \texttt{acherif@kau.edu.sa} \\
   \And
  Abdesssamad Imine\\
  Université de Lorraine\\
  CNRS, Inria, LORIA\\
 F-54000 Nancy, France\\
 \texttt{imine@loria.fr} \\
}

\begin{document}
\maketitle

\begin{abstract}
Semantic query expansion is fundamental to enhancing information retrieval performance, yet remains particularly challenging for Arabic language queries due to the scarcity of comprehensive semantic resources. Existing approaches face a critical dilemma: relying on limited Arabic-specific resources or leveraging rich English knowledge bases at the cost of potential query drift introduced during translation.
This paper presents SAHM (Semantic Arabic Hybrid Model), a novel framework that addresses these challenges through a multifaceted approach to Arabic semantic query expansion. SAHM seamlessly integrates the richness of English ontological knowledge with available Arabic linguistic resources while implementing mechanisms to mitigate query drift.
At SAHM's core is a fine-tuned ARABERT model that identifies and extracts salient terms from original queries, effectively reducing drift potential. We complement this with a specialized machine translation component optimized specifically for cross-lingual information retrieval contexts, ensuring high-fidelity Arabic-English term mapping.
SAHM leverages dual expansion pathways: (1) an ontology-based module that transforms Arabic terms into SPARQL queries for DBpedia knowledge extraction, and (2) a linguistic expansion module incorporating both paradigmatic relationships from Arabic WordNet and distributional semantics from Arabic word embeddings. The framework employs Cuckoo Search optimization to select the optimal subset of expansion terms, balancing semantic enrichment with relevance preservation.
Comprehensive evaluation through ablation studies demonstrates the significant contribution of each SAHM component. Comparative analysis against multiple large language models (LLMs), Google search results, existing Arabic query expansion techniques, and state-of-the-art English frameworks confirms SAHM's superior performance across diverse metrics. 
\end{abstract}

% keywords can be removed

\section{INTRODUCTION}
\label{sec:introduction}

\input{intro}

\section{RELATED WORK}
\label{sec:related works}

\input{RW}

\section{SAHM FRAMEWORK: DESIGN METHODOLOGY AND ARCHITECTURAL COMPONENTS}\label{sec:Proposed architecture}
\input{model}

\section{EXPERIMENTAL RESULTS AND DISCUSSION}\label{sec:results}
\input{experiments}

 \section{ CONCLUSION}\label{sec:conclusion}

This paper introduces SAHM, a novel framework that addresses the complex challenges of Arabic query expansion through an innovative hybrid approach integrating multiple expansion techniques with optimization.  

We employed two complementary expansion strategies—ontology-based expansion and linguistic expansion—to build a robust framework specifically designed for Arabic query expansion. To mitigate query drift, a common challenge in expansion techniques, we fine-tuned the ARABERT model to intelligently classify query terms as either important or not important. This critical preprocessing step ensures that only significant terms are passed to the expansion process, maintaining query focus and relevance.

In the linguistic expansion component, we enhanced coverage by collecting terms from two rich sources: Arabic WordNet and our custom-trained Arabic word embedding model. This dual-source approach allowed us to overcome the inherent vocabulary limitations of any single resource. Furthermore, to address the limitations of Arabic ontological resources, our ontology-based expansion leveraged DBpedia, a comprehensive English knowledge base. Since SAHM is designed to handle native Arabic queries, we implemented an AI-based machine translation model that achieves efficient and accurate translations of query terms into English, enabling effective exploration of concept relationships in DBpedia.

The cornerstone of SAHM's exceptional performance is our novel optimization module that applies the Cuckoo Search algorithm to determine the optimal combination of expansion terms. Our experimental evaluations demonstrated remarkable results, with SAHM achieving 97.5\% Mean Average Precision and 93\% Mean Average Recall—significantly outperforming both baseline approaches and existing state-of-the-art methods. Our rigorous ablation tests confirmed the substantial contribution of each module, with the optimization component proving particularly crucial, as its removal caused performance to plummet to just 8.1\% MAP.

Our comparative evaluations yielded particularly impressive results. SAHM consistently outperformed five leading large language models, including ChatGPT, GPT-4, Gemini, Llama, and Claude 3.5 Sonnet, despite these models' enormous training datasets and computational resources. When tested on Google search results, SAHM improved average precision by 9.7 percentage points (from 80.9\% to 90.6\%), demonstrating its practical impact in real-world search scenarios.

Furthermore, benchmarks against existing Arabic query expansion frameworks and state-of-the-art English techniques confirmed SAHM's superior performance across all evaluation metrics. SAHM outperformed the Arabic baseline method (90.6\% MAP, 85\% MAR), Okapi-BM25 (94\% MAP, 87\% MAR), and i-Dataquest (93.7\% MAP, 88\% MAR), establishing itself as the most effective Arabic query expansion framework available today.

For future work, we intend to enhance user experience in Arabic information retrieval systems by addressing dialectical Arabic queries, which present unique challenges due to regional linguistic variations. Additionally, we plan to extend SAHM's capabilities to handle Quranic queries, which require specialized processing due to the unique linguistic characteristics of Quranic Arabic, with its distinct rules and forms that differ significantly from modern standard Arabic. Finally, recognizing the increasingly multilingual nature of online communication, we aim to develop a model capable of effectively processing bilingual queries, addressing a significant limitation in current information retrieval systems that typically filter out non-Arabic terms during preprocessing.

%Bibliography
\bibliographystyle{unsrt}  
\bibliography{references}

\end{document}

%% file: intro.tex
The World Wide Web has evolved into a primary resource for information sharing and acquisition across industrial, academic, and research domains. The semantic web, in particular, establishes connections between information based on meaning rather than keywords, facilitating more effective information access to and retrieval of information~\cite{21}.

Information Retrieval Systems (IRS) serve as the fundamental technology to locate relevant information within large repositories. These systems process user queries as input and retrieve pertinent documents through sophisticated statistical computations that determine relevance and ranking.

A significant challenge facing IRS is the inherent variability in query formulation. Users with diverse backgrounds and levels of expertise express their information needs differently, often using terminology that may not precisely match the vocabulary within the relevant documents. The increasing prevalence of brief queries further complicates this challenge. Although traditional keyword-based search mechanisms attempt to match query terms with document content, they often fail when relevant documents utilize alternative terminology or more complex semantic structures. Consequently, more sophisticated search mechanisms are essential to accurately address user information needs~\cite{22}.

Query expansion represents one such advanced mechanism, in which the original query is augmented with semantically related terms to improve retrieval effectiveness. However, conventional query expansion approaches often struggle with linguistic complexities such as polysemy (words with multiple meanings) and synonymy (different words with similar meanings). Semantic query expansion addresses these limitations by incorporating meaning-based relationships between terms.

Semantic query expansion methodologies can be categorized into three primary approaches. The linguistic approach uses statistical semantic relationships derived from resources such as WordNet, capturing paradigmatic relationships between terms. The ontology-based approach utilizes formalized knowledge structures to identify semantically related concepts. The hybrid approach combines linguistic and ontological resources, integrating statistical patterns with structured knowledge representations to achieve more comprehensive expansion capabilities~\cite{23}.

Despite its demonstrated potential to enhance information retrieval performance, semantic query expansion faces several critical challenges, particularly in non-English contexts. The main challenge is the availability and quality of the expansion resources, which directly determine the relevance of candidate terms. For Arabic language users, this challenge is especially pronounced due to the significant disparity between the extensive semantic resources available for English and the comparatively limited resources for Arabic~\cite{26}. 
Current approaches to Arabic semantic query expansion mainly follow two divergent strategies, each with inherent limitations. The first strategy involves developing domain-specific frameworks tailored to particular subject areas, which, while effective within their intended domains, lack generalizability and require substantial redevelopment for cross-domain applications. The second strategy leverages the richness of English semantic resources by incorporating a translation phase, converting Arabic queries to English before expansion. However, this approach introduces translation errors that frequently lead to query drift —a phenomenon where the expanded query diverges semantically from the user's original intent, resulting in irrelevant retrieval outcomes.

The exponential growth of big data, particularly through social media and web platforms, has simultaneously presented opportunities and challenges for Arabic information retrieval. While this vast collection of data offers rich contextual information, its effective utilization requires sophisticated processing techniques beyond traditional information retrieval methods. Consequently, artificial intelligence approaches have become increasingly vital for addressing the complex challenges of Arabic semantic query expansion. These AI-driven techniques offer promising solutions to bridge resource gaps, minimize translation errors, and intelligently select expansion terms while preserving query intent, which represents the challenges SAHM aims to address through its hybrid architecture.

In our comprehensive survey of Arabic query expansion literature~\cite{ourServey}, we identified several critical research gaps that SAHM aims to address. Primarily, Arabic semantic query expansion has not adequately leveraged advances in machine learning and deep learning technologies that have transformed other areas of natural language processing. While these approaches offer significant potential for improving expansion quality, their application within Arabic information retrieval remains limited.

Additionally, existing approaches have largely neglected context-aware optimization techniques. For instance, \citet{1} applied optimization methods to individual terms in isolation, disregarding the semantic interactions between terms and their collective impact on the query intent preservation.

Moreover, despite the rapidly growing population of Arabic-speaking Internet users, research attention toward enhancing Arabic information retrieval systems remains disproportionately low compared to English and other European languages. The available Arabic frameworks predominantly focus on domain-specific applications~\cite{2,3,24}, lacking the generalizability required for broad implementation across diverse information needs.

These identified research gaps give rise to several critical questions:

\begin{itemize}
    \item To what extent can advanced artificial intelligence techniques enhance the efficacy of Arabic semantic query expansion?
    
    \item How might context-aware optimization algorithms identify the optimal combination of expansion terms while preserving the original query intent?
    
    \item What methodologies can effectively leverage the richness of English semantic resources while mitigating the challenges inherent in cross-lingual transfer?
    
    \item How can we develop robust mechanisms that seamlessly connect Arabic queries with multilingual knowledge bases and ontologies?
    
    \item In what ways might the integration of limited Arabic semantic resources with more extensive English resources create synergistic effects that exceed the value of either in isolation?
\end{itemize}

% SAHM addresses these questions through a novel architectural approach that synthesizes cross-lingual capabilities with advanced computational techniques. The framework strategically leverages the complementary strengths of existing English semantic resources and limited Arabic resources to create a more comprehensive expansion capability. This hybrid approach is augmented by incorporating state-of-the-art artificial intelligence techniques across multiple system components: deep learning for query term importance analysis, neural machine translation for cross-lingual mapping, and metaheuristic optimization for context-sensitive term selection. Together, these innovations enable more precise information retrieval that maintains query relevance even

% This work extends and implements the theoretical framework previously proposed in~\cite{25} to address significant challenges in Arabic semantic query expansion. The comprehensive approach leverages both limited Arabic linguistic resources and abundant English resources through innovative techniques. The primary contributions of this research are:

SAHM addresses these questions through a novel architectural approach that synthesizes cross-lingual capabilities with advanced computational techniques. The framework strategically leverages the complementary strengths of existing English semantic resources and limited Arabic resources to create a more comprehensive expansion capability. This hybrid approach is augmented by incorporating state-of-the-art artificial intelligence techniques across multiple system components: deep learning for query term importance analysis, neural machine translation for cross-lingual mapping, and metaheuristic optimization for context-sensitive term selection. Together, these innovations enable more precise information retrieval that maintains query relevance even when navigating the vast and complex landscape of web information.

Building upon the theoretical framework previously proposed in~\cite{25}, this work extends and implements a comprehensive solution to address significant challenges in Arabic semantic query expansion. Through innovative techniques that bridge limited Arabic linguistic resources with abundant English resources, SAHM makes several key contributions to the field of Arabic information retrieval:

\begin{itemize}
    \item Design and development of SAHM (Semantic Arabic Hybrid Model), a novel framework for Arabic query expansion that effectively bridges the resource disparity between Arabic and English languages, creating a rich term pool of semantically related concepts.
    
    \item Fine-tuning and optimization of an ARABERT model  specifically for Arabic term importance ranking, enabling precise identification of key query terms and mitigating query drift issues.
    
    \item Enhancement of cross-lingual capabilities through a specialized neural machine translation model calibrated to maximize Arabic-English translation accuracy for information retrieval contexts.
    
    \item Implementation of a sophisticated semantic mapping module that converts Arabic query terms into SPARQL queries, facilitating direct extraction of ontological relationships from DBpedia to enrich the expansion term candidates.
    
    \item Integration of multiple linguistic expansion techniques by synergistically combining Arabic WordNet lexical relationships with distributional semantics from Arabic word embeddings, capturing both explicit and implicit term associations.
    
    \item Application of the cuckoo search metaheuristic optimization algorithm to select the optimal subset of expansion terms, balancing query enrichment with relevance preservation to enhance retrieval performance.
    
    \item Comprehensive comparative evaluation of SAHM against multiple large language models (LLMs), Google search results, existing Arabic query expansion techniques, and state-of-the-art English frameworks, demonstrating the significant effectiveness of the approach across diverse retrieval scenarios and benchmarks.
\end{itemize}

Through this multifaceted approach, we address the primary limitations of existing Arabic query expansion methods, particularly the scarcity of comprehensive Arabic semantic resources and the challenges of query drift in morphologically rich languages.
% To the best of our knowledge, no one has yet consider focusing in the expansion of important terms only, applying three source for Arabic expansion or considering context-aware optimization. 
To the best of our knowledge, SAHM represents the first comprehensive framework that introduces three significant innovations to Arabic query expansion: (1) selective expansion focused exclusively on contextually important terms rather than all query terms, (2) a tri-source expansion approach that synergistically leverages English ontologies, Arabic WordNet, and distributional word embeddings, and (3) context-aware optimization using metaheuristic algorithms to determine the optimal expansion term set. This unique combination of techniques addresses the fundamental limitations of existing approaches in handling the morphological complexity and resource scarcity challenges specific to Arabic information retrieval.

%\subsection{Outline}

The remainder of this paper is organized as follows. Section~\ref{sec:related works} summarizes related works in Arabic query expansion and semantic search.
Section~\ref{sec:Proposed architecture} elaborates on the SAHM framework architecture and its modules.
Section~\ref{sec:results} presents and analyzes our experimental results and comparative evaluations.
Finally, Section~\ref{sec:conclusion} concludes the paper with a summary of contributions and directions for future research.

%% file: RW.tex
This section examines significant contributions to Arabic semantic query expansion, categorized by methodological approach: linguistic structure, ontology-based, and hybrid approaches. Unfortunately, there are less efforts that considered applying ontology-based, and hybrid approaches for Arabic. Most of the existing work for Arabic employed linguistic structure. In the following, we highlight key innovations while identifying limitations that SAHM addresses.

\medskip\noindent\textbf{Linguistic Structure Approach.} \citet{1} introduced a concept-based search tool (QSST) designed specifically for the Holy Quran, consisting of four main phases. In the first phase, a Quran dataset is created by manually annotating Quranic verses according to the ontology of Mushaf Al-Tajweed. The second phase involves word embedding, where feature vectors for words are generated by training a Continuous Bag of Words (CBOW) model on a large corpus of Quranic and Classical Arabic texts. In the third phase, feature vectors are calculated for both the input query and Quranic topics. Lastly, the most relevant verses are retrieved by calculating the cosine similarity between the topic vectors and the query vectors. Although their work enhanced retrieval results, it is considered a domain-specific framework as it focuses solely on the search process within a specific area.

\citet{4} developed an Arabic QAS framework that matches new queries with existing ones in the dataset. To enhance efficiency, they categorized the dataset using the MNB NER classification technique. This approach allows for a quick search through stored queries when a user enters a query. If the query is not found, the system uses the ELMo model to vectorize the input query and identify the closest match. The ELMo model employs bi-directional LSTMs to generate context-sensitive vectors for a sentence, meaning the same term can have multiple vectors based on its usage within the sentence. The matching process then relies on cosine similarity to select the best match. Unfortunately, they used query matching instead of expansion, which would be insufficient in general cases.

\medskip\noindent\textbf{Ontology Approach.} Similar to \citet{1}, \citet{3} introduced a Quran-based search engine that incorporates a Quranic ontology. After lemmatizing each word in the query, the system gathers candidate terms from the Quranic ontology by collecting all child nodes related to the query term. Additionally, it retrieves terms that are semantically related to the original query terms. However, while their framework is a domain-specific search tool, it shares a limitation: the expansion process treats each word individually without accounting for the overall context of the query.

\medskip\noindent\textbf{Hybrid Approach.} In their work, \citet{1} attempted to overcome the lack of Arabic resources useful for expansion. Their approach derived candidate terms from word embeddings, WordNet, and term frequency from pseudo-relevant documents (PRD). They assigned weights to each term by calculating the similarity or relatedness between it and all query terms. Consequently, each candidate term was assigned three weights, one from each source. After that, they applied the PSO algorithm to choose the optimal weight for the term. The main limitation of their work is that they did not consider the context of the query. They tested each term individually and did not focus on the final combination of terms for the expansion.

\medskip\noindent\textbf{Gaps in Current Research.} Our observations in \citet{ourServey} revealed that recent literature on query expansion has a limited focus on Arabic. Additionally, most existing Arabic frameworks fall short in integrating AI techniques like machine learning and optimization. Few have addressed the scarcity of Arabic resources, resulting in a lack of hybrid frameworks. Lastly, most Arabic frameworks are tailored to specific domains rather than being designed for general-purpose use.

%% file: model.tex
\begin{figure*}
\centering
\includegraphics[width=\textwidth]{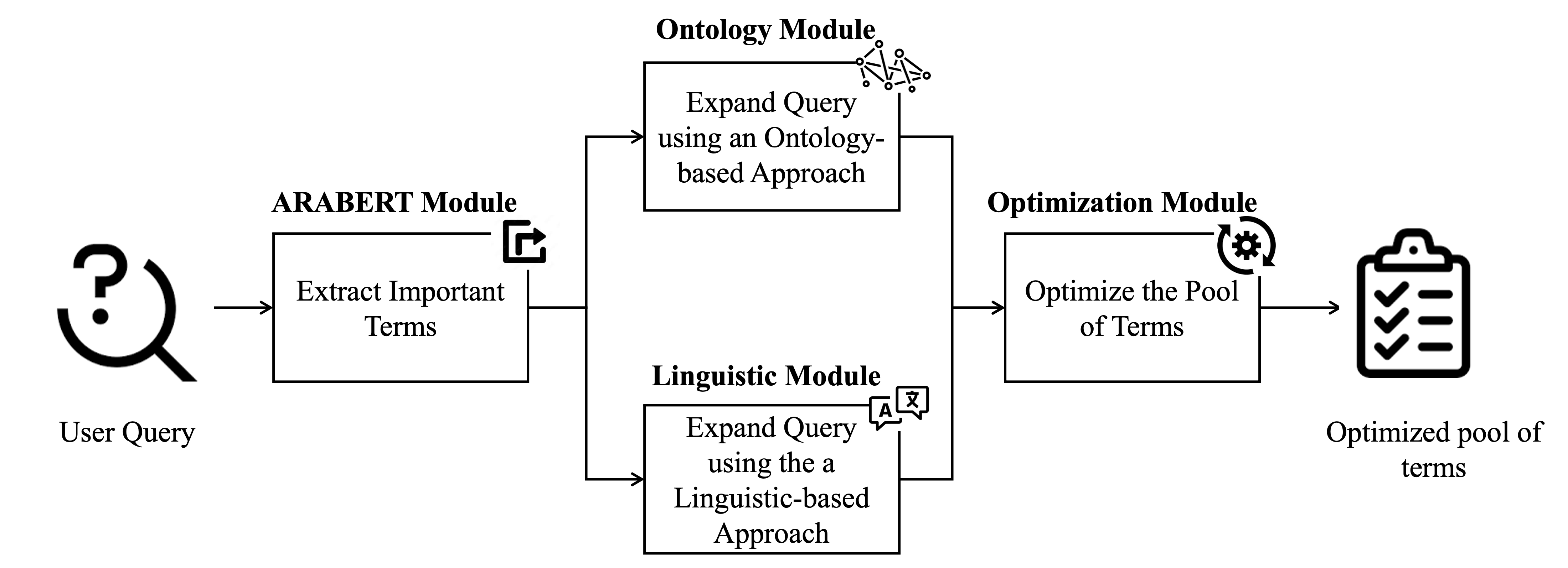}
\centering
\caption{SAHM Framework}
\label{framework}
\end{figure*}

In SAHM, the aim is to construct a hybrid system that leverages both rich English and limited Arabic sources for semantic expansion. As illustrated in Figure~\ref{framework}, SAHM consists of two main expansion processes: ontology and linguistic expansion. First, the query is passed to the ARABERT module to identify the important words. Then, the collected important words are sent to the ontology and linguistic modules simultaneously. As a result, a pool of related terms is established from these sources, containing a large number of terms. Finally, this pool is passed to the optimization module to achieve the optimal combination of terms for expansion. The following sections elaborate on the details of each module.

\subsection{Terms Extraction}
This module aims to extract the important words from the user's query. Since SAHM targets Arabic queries, we chose a transformer-based model for Arabic language understanding, i.e., ARABERT. First, we introduce ARABERT. Then, we elaborate on the fine-tuning process we performed in order to adapt this model into SAHM.

Generally, query drifting is one of the main challenges in the query expansion process. It occurs when adding new terms to a query shifts its purpose in a different direction, resulting in the retrieval of irrelevant documents~\cite{18}. Since SAHM follows a hybrid approach, it collects a large pool of terms, increasing the possibility of query drifting. Therefore, SAHM targets only the important terms in the user's query and expands them.

Mainly, ARABERT is a transformer-based model for Arabic language understanding~\cite{19}. It is built on the Transformer architecture, which was introduced in the famous paper "Attention Is All You Need" by~\cite{mt15}. This architecture relies on a mechanism called self-attention, allowing the model to understand the context of words by looking at their relationships within a sentence. BERT-Base mechanism~\cite{71} was applied to build ARABERT, which has 12 encoder layers and 12 attention heads. Besides, 4B words, i.e., 70M sentences were used for the training.

\begin{figure}[h]
\centering

\includegraphics[width=\textwidth]{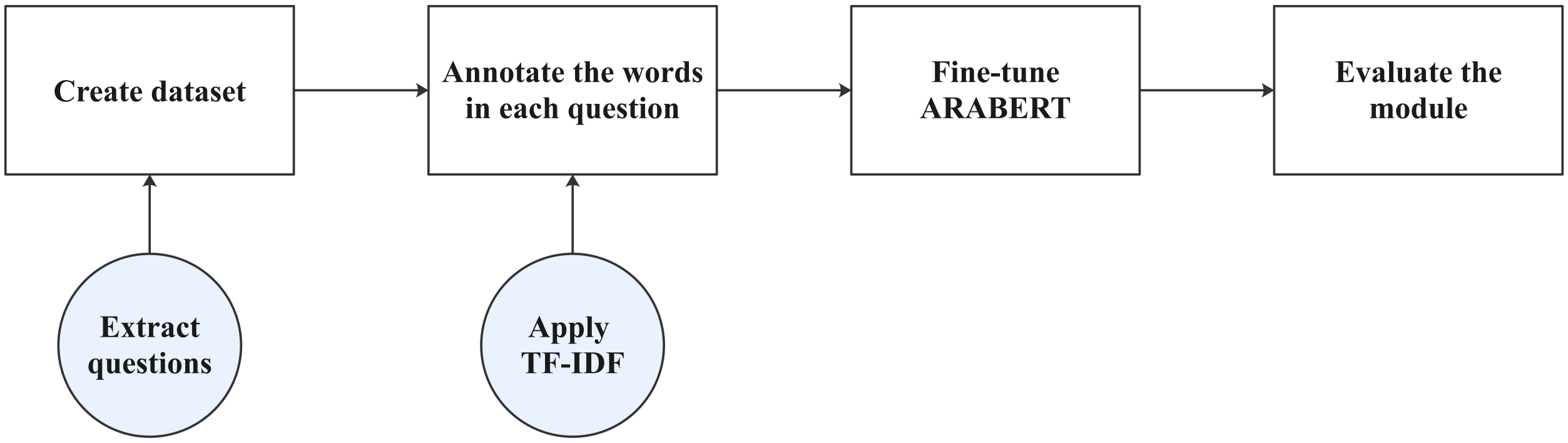}
\caption{ARABERT Module Steps}
\label{ARABERT}
\end{figure}

We fine-tuned ARABERT to classify the user's query terms, distinguishing between important and non-important terms. To perform the fine-tuning process, we followed the pipeline shown in Figure~\ref{ARABERT}

\subsubsection{Dataset Creation}
\begin{figure}[h]
\centering
\includegraphics[width=12cm, height=12cm]{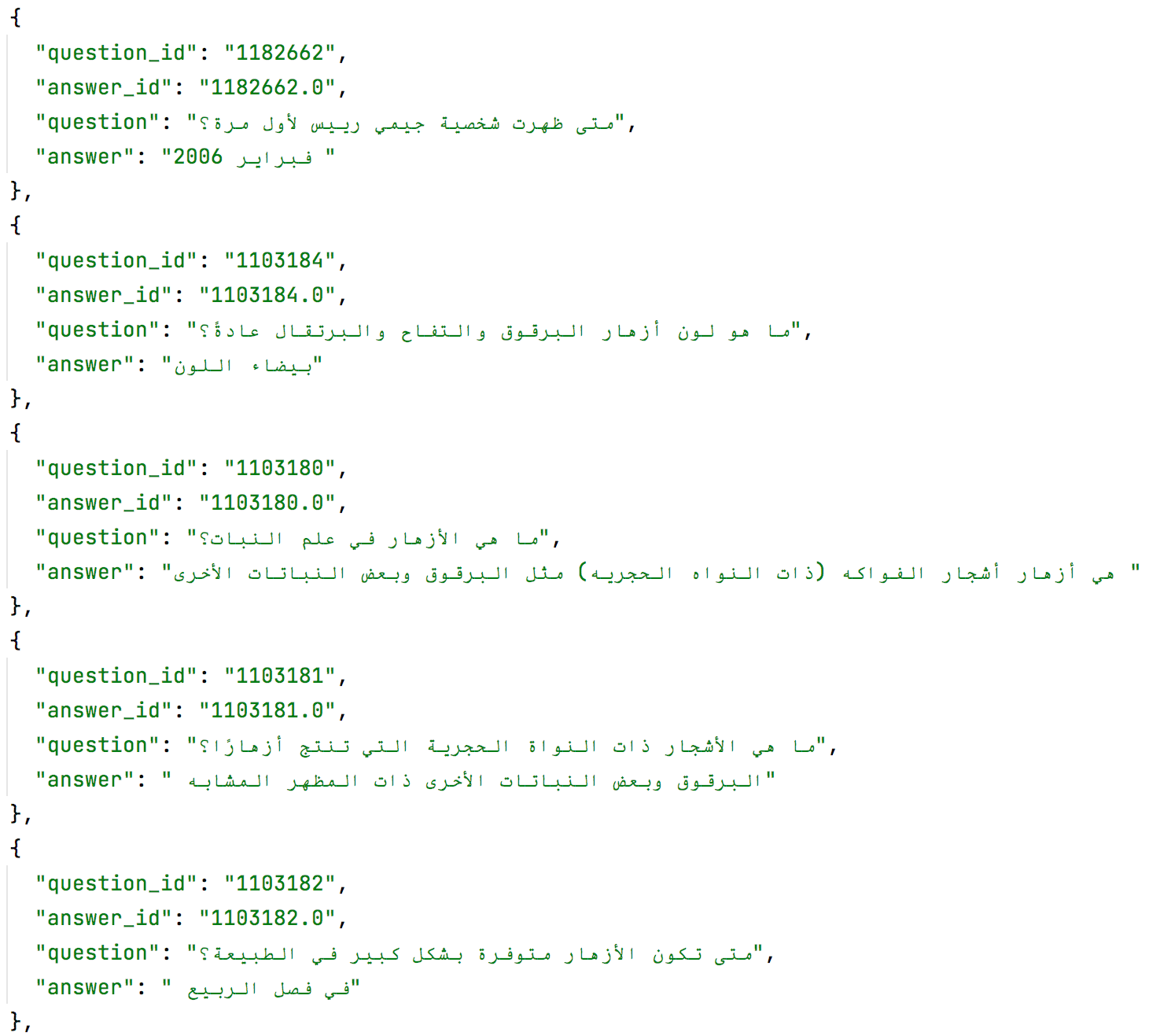}
\caption{A Subset of the Used Dataset~\cite{20}}
\label{ARABERT dataset}
\end{figure}

To fine-tune the ARABERT model, an appropriate annotated dataset was required. Given the limited availability of Arabic question datasets, we utilized a collection from~\cite{20} containing approximately 26k questions/answers pairs\footnote{https://github.com/husseinmozannar/SOQAL/blob/master/data/arcd-test.json}. As illustrated in Figure~\ref{ARABERT dataset}, we extracted only the question components from this collection to create our training dataset, which then served as the foundation for the subsequent processing steps.

\subsubsection{Questions Annotation}
For annotation, the aim is to target words that are important within the question. Therefore, TF-IDF was applied. Indeed, TF-IDF is a statistical model that aims to identify the importance of each word to a specific document in a collection of documents. In doing so, it computes the weight of each word based on its appearance in the document; however, it is offset by the number of documents that contain the word. The main logic behind TF-IDF is that it gives high attention to words that rarely appear in the corpus~\cite{8}.

Therefore, TF-IDF was utilized to highlight words that appear less frequently in the dataset's questions. Words that occur often are usually stop words or interrogative terms. Such words are not suitable for expansion and are therefore not considered important.

\subsubsection{ARABERT Fine-tuning and Evaluation}

To fine-tune the AraBERT model, we utilized Google Colab. We used Hugging Face’s transformers library to work with pretrained models. Additionally, we mounted Google Drive via \texttt{google.colab} to read from and write to files stored in the user’s Drive. This setup is essential for saving intermediate results and accessing datasets during training on Google Colab. The specific environment configuration is detailed in Table~\ref{ARABERT hyperparams}.
% Figure~\ref{fig:arabert-finetuning} illustrates the complete fine-tuning process utilized in our implementation.
All labels are expected to be lists or arrays (e.g., $[0, 1, 1, 0]$), thus they are stored in a format that can later be parsed using Python’s \texttt{eval()} function.

The dataset was split into training and testing sets, with 80\% used for training and 20\% for testing. To handle large datasets efficiently, we defined a generator that takes in sentences and labels, groups them into batches of a specified size, and yields those batches one at a time. This approach ensures that all data are included, even if the last batch is not full.

We then loaded the tokenizer from the pretrained AraBERT model (\texttt{bert-large-arabertv02}). The tokenizer was customized using a helper function called \texttt{simpleTokenizer}, which utilized the Stanza\footnote{\url{https://stanfordnlp.github.io/stanza/}} tokenizer.

The \texttt{simpleTokenizer} adds specific words from the dataset directly to the tokenizer’s vocabulary, preventing Arabic words from being split into subwords and thus helping preserve semantic integrity.

Next, we initialized another variant of AraBERT (\texttt{bert-base-arabertv02}) with \texttt{num\_labels=2}, indicating a binary classification task. After initialization, we updated the tokenizer’s vocabulary size in the model to ensure it could handle the newly added tokens.

We then defined a custom dataset class to handle the tokenization of sentences and the alignment of token-level labels with the tokens produced by the tokenizer. Each sentence-label pair is tokenized, and a special label alignment step ensures that labels are mapped correctly to their respective tokens. Tokens not associated with any word (e.g., padding or subword tokens) are masked with $-100$, which instructs the loss function to ignore them during training.

The batches yielded by the generator were converted into a list of custom dataset instances. These datasets were merged into a single large dataset for model training and evaluation using PyTorch’s \texttt{ConcatDataset}.

Finally, we utilized the \texttt{Trainer} class from Hugging Face Transformers to perform the training process. We evaluated the model using the \texttt{predict} mechanism provided by the \texttt{Trainer} class on the test dataset, which returns predictions and true labels. We filtered out the ignored indices ($-100$) and flattened both predictions and labels for evaluation.

\begin{table}[ht]
\centering
\caption{ARABERT Fine-tuning Hyperparameters}\label{ARABERT hyperparams}
\begin{tabular}{llll}
\toprule
\textbf{Parameter} & \textbf{Value} & \textbf{Description} \\
\midrule
Learning rate & 2e-5 & Initial learning rate for Adam optimizer \\\midrule
Batch size & 32 & Number of samples per batch \\\midrule
Epochs & 3 & Number of complete passes through the training dataset \\\midrule
Weight decay & 0.01 & L2 regularization parameter \\\midrule
Warmup steps & 500 & Number of steps for learning rate warmup \\\midrule
Max sequence length & 128 & Maximum number of tokens per sequence \\\midrule
Optimizer & AdamW & Optimizer with weight decay correction \\
% \midrule
%Scheduler & Linear & Learning rate scheduler type \\\midrule
%Gradient accumulation & 1 & Number of steps before performing a backward pass \\
\bottomrule
\end{tabular}
\end{table}

\begin{table}%[]

\caption{ARABERT Classification Results}\label{ARABERT result}
\centering
\begin{tabular}{lllll}
\toprule
\textbf{Class} & \textbf{Precision} & \textbf{Recall} & \textbf{F1-score} & \textbf{Support} \\
\midrule
Not important & 98\% & 96\% & 97\% & 19,914 \\
\hline
Important & 96\% & 98\% & 97\% & 18,608 \\
\hline
Accuracy & - & - & \textbf{97\%} & 38,522 \\
\bottomrule
\end{tabular}
\end{table}

As illustrated in Table~\ref{ARABERT result}, the “Not important” class achieved high precision (i.e., few false positives) and slightly lower recall (i.e., some false negatives). Conversely, the “Important” class achieved high recall (i.e., few false negatives) and slightly lower precision (i.e., some false positives). The F1-scores for both classes are identical at 97\%, indicating balanced performance.

Overall, the evaluation results indicate that the model generalizes well. Moreover, they show that both classes are handled fairly and consistently. This module will classify the terms from the user’s query and pass them to the expansion modules.

\subsection{Ontology module}
% This module is responsible for collecting terms from the ontology source, DBpedia. It takes the important terms from the user's query and creates the SPARQL query to fetch DBpedia. 

% In this phase, four main steps are accomplished, as illustrated in Figure~\ref{SPARQL}. First, we translate the terms using a machine translation model. Then, the translated terms are used to construct the SPARQL query. After that, we fetch DBpedia using the generated SPARQL query. Finally, we cleaned the results after the fetching process and constructed the terms pool. 

This module is responsible for collecting terms from the ontology source, DBpedia. It takes the important terms from the user's query and creates the SPARQL query to fetch relevant information from DBpedia.

\begin{figure}[h]
\centering
\includegraphics[width=\textwidth, height=4in]{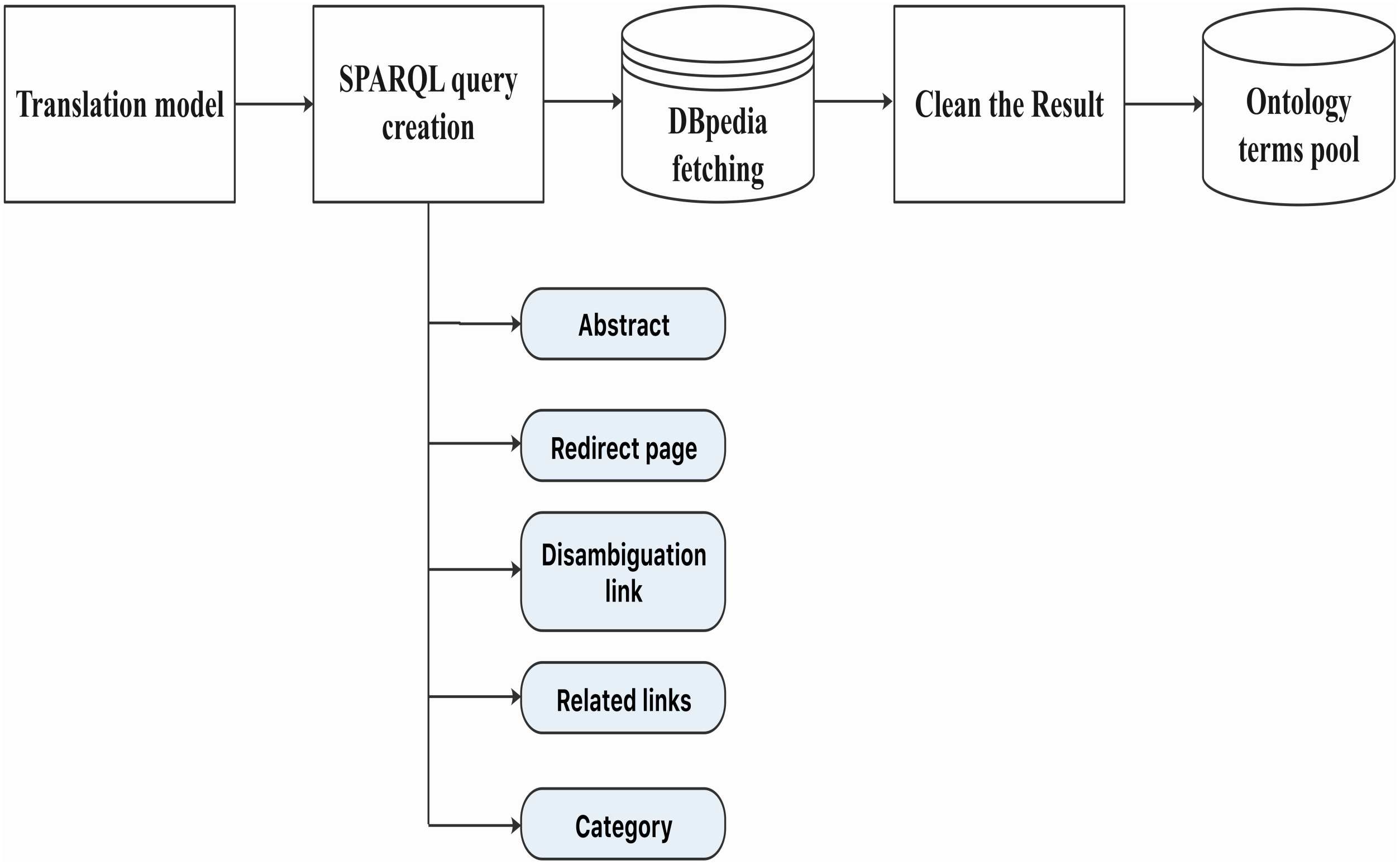}
\caption{Ontology Module Steps}
\label{SPARQL}
\end{figure}

As illustrated in Figure~\ref{SPARQL},   the ontology module operates through a multi-step process to expand the query terms. The process consists of two main paths: the primary sequence flow and several specialized query operations.

\paragraph{Primary Sequence Flow:} The main workflow follows four sequential steps:
\begin{enumerate}
    \item \textbf{Translation Model:} Important terms identified from the user's query are first translated using a machine translation model. This is essential for ensuring compatibility with DBpedia's primarily English-based knowledge base.
    
    \item \textbf{SPARQL Query Creation:} The translated terms are used to construct SPARQL queries. These queries are designed to retrieve relevant structured data from DBpedia's semantic database.
    
    \item \textbf{DBpedia Fetching:} The system executes the generated SPARQL queries against the DBpedia endpoint, retrieving structured data related to the query terms.
    
    \item \textbf{Result Cleaning:} The retrieved data undergoes cleaning and processing to remove irrelevant information, normalize formats, and handle any inconsistencies in the data.
    
    \item \textbf{Ontology Terms Pool:} Finally, the cleaned results are compiled into an ontology terms pool, which serves as a resource for query expansion and enhancement.
\end{enumerate}

\paragraph{Specialized Query Operations:} In addition to the main sequence, the SPARQL query creation step branches into five specialized query types to gather comprehensive information:

\begin{itemize}
    \item \textbf{Abstract:} Retrieves concise summaries and definitions of terms to capture their core meaning.
    
    \item \textbf{Redirect Page:} Handles alternative names and redirects in DBpedia to ensure we capture information even when terms have multiple representations.
    
    \item \textbf{Disambiguation Link:} Resolves ambiguous terms by retrieving possible interpretations and their contexts.
    
    \item \textbf{Related Links:} Obtains terms semantically connected to the query terms, expanding the conceptual network.
    
    \item \textbf{Category:} Extracts categorical information to understand the hierarchical classification of terms within DBpedia's knowledge organization.
\end{itemize}

These specialized queries enrich the ontology terms pool with diverse semantic information, allowing for more comprehensive query expansion. The parallel execution of these specialized queries ensures that we capture the full semantic context of the user's query terms while maintaining computational efficiency.

The ontology terms pool generated through this process provides a rich semantic foundation for enhancing the original query, allowing our system to better understand the user's intent and retrieve more relevant results.

Finally, the cleaned results are compiled into an ontology terms pool, which serves as a resource for query expansion and enhancement.
The ontology terms pool generated through this process provides a rich semantic foundation for enhancing the original query, allowing our system to better understand the user's intent and retrieve more relevant results.

\subsubsection{Arabic-English Translation Model}
One of our key contributions is leveraging existing English resources like DBpedia. However, DBpedia can only be queried using SPARQL, which requires English input. Since SAHM is designed to handle Arabic queries from users, it becomes essential to translate the terms into English to search for their related concepts in DBpedia.

To accomplish this goal, we adapted an AI-based machine translation model to achieve efficient translations and avoid ambiguities. Selecting the appropriate model was a critical step. Therefore, we started by identifying popular translation models. Then, we tested their performance using an Arabic-English dataset with paired sentences. Based on these tests, we selected the model that demonstrated the best results.

\begin{table}%[]
\caption{Summary of the Popular AI-based Machine Translation Models}\label{machine translation}
\begin{tabular}{lll}
\toprule
   \textbf{Model}  & \textbf{Availability} & \textbf{Access Type}\\
\midrule
OpenAI's GPT-4 & Subscription required for API access & Online and required prompting\\
  \hline
 Google Translate API  & Subscription required for API access & Online  \\
  \hline
    Microsoft Translator  & Subscription required for API access & Online \\
  \hline
     Meta's NLLB & Available  & Offline\\
  \hline
 MarianMT  & Available & Offline \\
  \hline
    IBM Watson Language Translator & Subscription required for API access & Online \\
\bottomrule
\end{tabular}
\end{table}

As illustrated in Table~\ref{machine translation}, we selected availability and access type as our primary criteria. It was crucial to select a model that is both accessible and capable of offline functionality to integrate seamlessly into SAHM. This ensures the framework remains free of potential delays caused by subscription limitations or internet connectivity issues. Based on these considerations, we selected Meta's NLLB and MarianMT models for further evaluation.

Next, we evaluated the models using the BLEU (Bilingual Evaluation Understudy) score test. The BLEU score is a widely used performance metric that measures the quality of machine-translated text by comparing it to a set of high-quality reference translations~\footnote{https://cloud.google.com/translate/automl/docs/evaluate}. The score ranges from zero to one, where zero indicates minimal overlap and poor quality, while one represents substantial overlap and high-quality translation. BLEU is calculated based on the precision of n-gram matches between the translation results and the reference translations, as shown in Equation~\ref{eq:1}.

\begingroup\makeatletter\def\f@size{8}\check@mathfonts
\def\maketag@@@#1{\hbox{\m@th\large\normalfont#1}}%
\begin{equation}\label{eq:1}
BLEU = BP \cdot \exp \left( \sum_{n=1}^{N} w_n \log p_n \right)
\end{equation}

where
\begin{equation}\label{eq:2}
BP =
\begin{cases}
1, & \text{if } c > r \\
e^{(1 - r/c)}, & \text{if } c \leq r
\end{cases}
\end{equation}

and 
\begin{equation}\label{eq:3}
p_n = \frac{\sum_{\text{all n-grams}} \min(\text{count in candidate}, \text{count in reference})}{\sum_{\text{all n-grams in candidate}} \text{count}}
\end{equation}
\endgroup

\(BP\) represents the Brevity Penalty. It is applied if the candidate translation is shorter than the reference, hence preventing short translations from gaining a high score. It is computed as illustrated in Equation~\ref{eq:2}, where \(c\) is the length of the candidate translation and \(r\) is the length of the reference translation.

\(p_n\) is n-gram precision, which is the precision for each n-gram order. \(N\) is the maximum n-gram order and \(w_n\) is the weight for each n-gram.

A low BLEU score indicates that the machine-translated output has little to no overlap with the reference translation, signifying low quality. In contrast, a higher score (>40\%) suggests a substantial overlap with the reference translations, indicating high quality.

We used the dataset from~\cite{17} for evaluation. As shown in Table~\ref{NMT-results}, which presents the BLEU scores for both Meta's NLLB and MarianMT, Meta's NLLB model achieved a higher score (51\% compared to 34\% for MarianMT). Consequently, we selected Meta's NLLB to translate the user's Arabic query into English, preparing it for the SPARQL translation module. This model was developed as part of Meta's No Language Left Behind initiative and provides high-quality translation while maintaining offline capability through Hugging Face Transformers.

\begin{table}
\centering
\caption{BLEU Scores of the Selected Translation Models}
\label{NMT-results}
\begin{tabular}{lll}
\toprule
\textbf{Model} & \textbf{Availability} & \textbf{BLEU Score} \\
\midrule
Meta's NLLB & Available & 51\% \\
  \hline
MarianMT & Available & 34\% \\
\bottomrule
\end{tabular}
\end{table}

\subsubsection{SPARQL Query Creation}
In this module, the entered query is translated into a SPARQL query, which is then sent to DBpedia to regain related terms. This step is important for our ontology expansion, which is based on leveraging English resources to collect related terms effectively. 

To accomplish this, we first perform SPARQL Query Creation. This function generates a SPARQL query to retrieve information from DBpedia for a given list of topics. It begins by defining common SPARQL prefixes such as dbo: for the DBpedia ontology and rdfs: for schema definitions. The function then loops over each topic in the input list and builds a UNION block for that topic. Each block looks for the topic label (in English) and attempts to retrieve various optional properties related to the resource.
In fact, we focus on the properties of DBpedia that are suitable for creating a pool of related terms. Specifically, we utilized the following properties:
\begin{itemize}
\item dbo:wikiPageRedirects: Captures synonyms or alternate names for an entity.
\item dbo:wikiPageDisambiguates: Identifies related or similar terms.
\item dbo:subject: Captures the categories to which an entity belongs.
\item dbo:relatedLink: Provides links to related entities.
\end{itemize}
Therefore, for each query term, we collect the following properties: abstract, redirect page, disambiguation link, related links, and category. 

The abstract is filtered to only return Arabic versions using FILTER (lang(?abstract) = "ar"). Additionally, a BIND clause is used to attach the original topic string to each result, allowing the function to group results later by topic. After generating all these blocks, they are joined into a single query using the UNION keyword, and the completed query string is returned.

Second,   DBpedia Fetching is performed. This function uses the SPARQL query generated by previous funtion to fetch data from the DBpedia endpoint. It starts by creating a SPARQLWrapper instance for the DBpedia SPARQL endpoint and sets the query and the return format (JSON). Once the query is executed, it processes the results. Each result includes information like the abstract, redirect, disambiguation, related link, and category, depending on availability. The function groups the returned data by topic, organizing the information for each topic in a structured way. This organization makes it easy to display or analyze the results. Finally, it compiles the values into a list of paragraphs, each summarizing the findings for a single topic. The paragraphs are returned, ready for display or further processing.

After that, we construct the Candidate Terms Pool. The process is designed to filter a list of Arabic words by removing irrelevant or "stop" words. These stop words are predefined in an extensive list that includes common Arabic prepositions, pronouns, particles, question words, numbers, days, months, currencies, verb roots, and other frequently occurring words that are generally not informative in tasks such as information retrieval or text classification. When the function is called, it iterates through each word in the input list. If the word is not found in the stop words list, it is considered important and is appended to the filtered results list. The final result is a cleaned list that includes only the meaningful or relevant words from the original input, which can be useful for further processing in the query expansion process. Finally, the final cleaned results are used to create a comprehensive terms pool, which will be fed into the optimization module.

\subsection{Linguistic Module}
This module handles the linguistic expansion using the Arabic Wordnet~\cite{5} as an expansion source. It aims to collect relevant terms by applying a semantic similarity measurement based on a specific threshold.

\begin{figure}
\centering
\includegraphics[width=4in, height=4in]{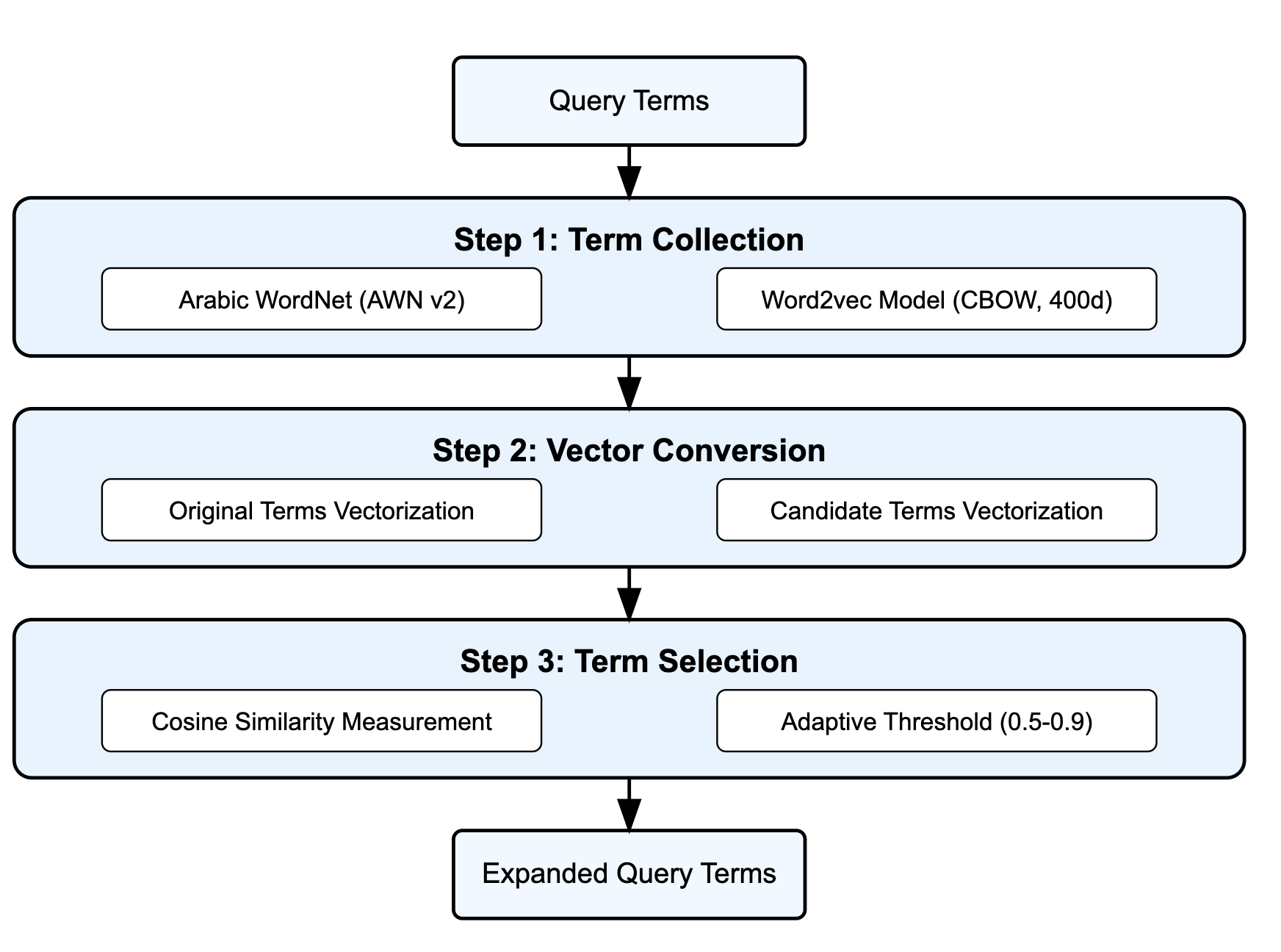}
\caption{Linguistic Module Steps}
\label{linguistic module steps}
\end{figure}

The linguistic expansion process consists of three fundamental steps, as illustrated in Figure~\ref{linguistic module steps}. First, all the related terms are collected from Arabic Wordnet and our trained Arabic word embedding model. Then, the original terms and the candidate terms from Arabic Wordnet are converted to vectors by using a word embedding mechanism. To perform the conversion, we trained our own word embedding model using an Arabic corpus. Finally, all the candidate terms obtain similarity scores by applying a similarity measurement, and the terms with scores above the threshold are selected as final terms.

\subsubsection{Arabic WordNet Expansion}
\begin{figure}[h]
\centering
\includegraphics[width=4in, height=4in]{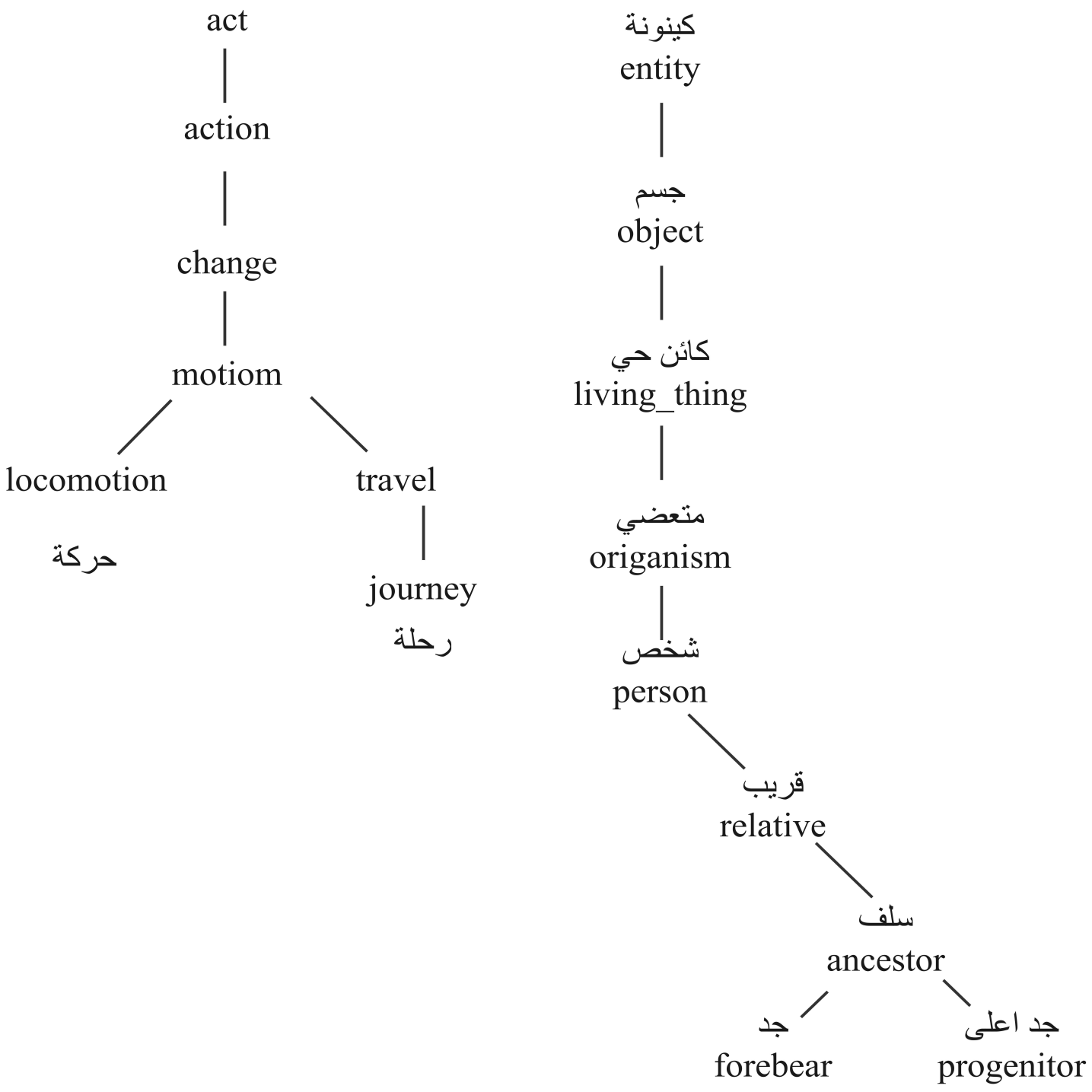}
\caption{A Portion of Arabic Wordnet Noun Hierarchy~\cite{7}}
\label{AWNGraph}
\end{figure}

In this step, we use an external source for Arabic expansion, which is Arabic Wordnet.
Arabic Wordnet~\cite{5} was developed to support natural language processing for Arabic. It contains 11,269 concepts~\cite{1}. We are using a recent release of the Wn library, which is a Python library developed for exploring information in Wordnets. Wn is a multilingual library that supports Wordnets for multiple languages, including Arabic. For our purpose, we are using Arabic WordNet (AWN v2). In Arabic WordNet, each concept is assigned synsets that have similar meanings, as shown in Figure~\ref{AWNGraph}. Therefore, we treat the synsets as candidate terms for the original query terms. Table~\ref{synsets example} shows some examples of Arabic Wordnet synsets.

\begin{table}
\centering
\caption{Arabic Wordnet Synsets Examples}
\label{synsets example}
\begin{tabular}{ll}
\toprule
\textbf{Arabic word} & \textbf{Arabic Wordnet synsets}\\
\midrule
\makeatletter
\bgroup\beginR\fontencoding{LAE}\selectfont مرض\endR\egroup & 
\makeatletter\bgroup\beginR\fontencoding{LAE}\selectfont داء \endR\egroup\\
\hline
\makeatletter
\bgroup\beginR\fontencoding{LAE}\selectfont بيت \endR\egroup & 
\makeatletter\bgroup\beginR\fontencoding{LAE}\selectfont مكان \endR\egroup\\
\hline
\makeatletter
\bgroup\beginR\fontencoding{LAE}\selectfont ابن \endR\egroup & 
\makeatletter\bgroup\beginR\fontencoding{LAE}\selectfont نجل \endR\egroup\\
\hline
\makeatletter
\bgroup\beginR\fontencoding{LAE}\selectfont جميل \endR\egroup & 
\makeatletter\bgroup\beginR\fontencoding{LAE}\selectfont جميل \endR\egroup\\
\bottomrule
\end{tabular}
\end{table}

\begin{table}
\centering
\caption{Arabic Wordnet VS. Arabic Word2vec Examples}
\label{word2vec synsets example}
\begin{tabular}{ll}
\toprule
\textbf{Arabic word} & \textbf{Arabic Word2vec synsets}\\
\midrule
\makeatletter
\bgroup\beginR\fontencoding{LAE}\selectfont مرض \endR\egroup & 
\makeatletter\bgroup\beginR\fontencoding{LAE}\selectfont داء, عضال, اعتلال \endR\egroup\\
\hline
\makeatletter
\bgroup\beginR\fontencoding{LAE}\selectfont بيت \endR\egroup & 
\makeatletter\bgroup\beginR\fontencoding{LAE}\selectfont المنزل, القصر, الفندق, الشقة \endR\egroup\\
\hline
\makeatletter
\bgroup\beginR\fontencoding{LAE}\selectfont ابن \endR\egroup & 
\makeatletter\bgroup\beginR\fontencoding{LAE}\selectfont نجل, وريث, ولد, طفل \endR\egroup\\
\hline
\makeatletter
\bgroup\beginR\fontencoding{LAE}\selectfont جميل \endR\egroup & 
\makeatletter\bgroup\beginR\fontencoding{LAE}\selectfont جذاب, وسيم, خلاب, اخاذ, انيق, فاخر, رائع \endR\egroup\\
\bottomrule
\end{tabular}
\end{table}

\subsubsection{Word Embedding Expansion}
To create a mathematical representation of the terms, we trained an Arabic word embedding model. In fact, we built 108 models with different values of hyperparameters to train and test the optimal model for Arabic. To construct the corpus for training, we used Wikipedia, Arabic news articles, and 32 Arabic books. We combined the three corpora as one corpus to train a specific model that meets our goals. After that, we trained the models with a variety of hyperparameters: approach type, approach structure, vector size, and window size. For approach type, we tested Word2vec and Fasttext approaches with both Skip-gram and CBOW structures. Furthermore, we tested them with 200, 300, and 400 vector sizes and with window sizes of 5, 7, and 10. Finally, we tested the models after training them by applying the analogy test, sentiment analysis, and similarity test. All the experimental details can be found in our work in~\cite{8}.

Since the main purpose of our embedding model is to provide suitable vectors of words for similarity testing, we focused on the models that performed best in the similarity test. 
Therefore, after analyzing the hyperparameter effects along with the size of the corpus, we chose a Word2vec model with a CBOW structure, a vector size of 400, and a window size of 5.

Furthermore, although Arabic WordNet has been used as an Arabic synset source, it still lacks diversity of vocabulary. Since our goal is to try to overcome the lack of Arabic resources, we use our trained word embedding model to collect related terms. This is accomplished by using the function (most\_similar) provided by the Fasttext library. In fact, in some cases, the model can provide more candidate terms than Arabic WordNet, as illustrated in Table~\ref{word2vec synsets example}, where it provided more candidate terms than Arabic WordNet illustrated in Table~\ref{synsets example}.

\subsubsection{Similarity Measurement}
In this phase, the candidate terms are selected. The selection is performed based on the relationship between the original query terms and the candidate terms. The similarity between them is the key to finalizing the list of relevant candidate terms.

To perform the measurement, we chose cosine similarity to handle the similarity scoring.

\medskip
\textbf{Cosine Similarity.}
Regardless of their size, cosine similarity shows the similarity between two documents based on the cosine angle between their vectors in the vector space. The similarity range is from 1 to -1, where 1 means that the documents are very similar and almost identical. The narrower the angle, the more similarity between the documents~\cite{9}. It is calculated as follows:
\begin{equation}
C(A,B) = \frac{A\cdot B} {||A|| \cdot ||B||}
\end{equation}
, where $A \cdot B$ is the dot product of vectors A and B, and $||A||$ and $||B||$ are the Euclidean norms (lengths) of vectors A and B, respectively.

In fact, when we trained our own model for word embeddings, each word is represented as a vector in a continuous vector space and each word has magnitudes and directions. Words with similar meanings have similar directions in the space. This is due to the fact that the model was trained using a large corpus. Furthermore, during the training process, the model was able to assign similar feature values to words with similar meanings, which gives the impression of them having the same direction. Therefore, to measure the similarity between two terms, we should focus on the direction of each word.

Furthermore, in order to determine which measurement algorithm suits our purpose the best, we established several criteria to compare them. First, since we are considering two words, the algorithm should support word comparison rather than string comparison. Therefore, algorithms such as Jaccard similarity and Dice coefficient are not suitable for our goal since they focus on string comparison~\cite{13}. Second, a major factor in our framework is to perform similarity measurement computations with as little time consumption as possible. Accordingly, the algorithm should be independent, that is, it can perform the measurement without the need for an external corpus. Hence, SVD is less likely to serve our purpose, as it is a corpus-based algorithm~\cite{11}~\cite{12}. Third, as illustrated previously, the direction of words indicates their semantic relatedness. Thus, the algorithm should calculate the words' directions and compare them, rather than focusing on their magnitudes. Therefore, the Euclidean distance and the Block distance are not suitable to determine the direction of the words~\cite{14}~\cite{15}. Finally, since words are represented as continuous vectors, the total number of features will be high. Thus, the algorithm should be scale-insensitive in terms of features. Unfortunately, Euclidean distance and Block distance are greatly affected by the scale of features, since they are influenced by the magnitudes of the individual components (features) in the vectors being compared.

Therefore, the algorithm that can fit our problem should support word comparison, be independent, focus on vector directions, and be feature scale-insensitive. Thus, the cosine similarity algorithm fits our problem. It is used to compare two words, does not require any external resources, uses directions of vectors to determine their closeness, and is not sensitive to feature scale.

\subsubsection{Adaptive Threshold}
To select certain candidate terms, a threshold should be used. It prevents the framework from producing unrelated candidate terms. The threshold determines the minimum value of cosine similarity score for candidate term selection.

We define a dynamic threshold to avoid having an empty set of candidate terms. This technique was inspired by~\cite{10}, where they used a dynamic threshold to select real-time tweets. This minimizes the trade-off as much as possible. At first, the threshold is given a high score, $0.9$. If the number of obtained terms is less than 5, then the threshold is decreased. The threshold continues to decrease as long as the number of obtained terms is less than 5. However, the minimum value of the threshold is $0.5$ to maintain the quality of the candidate terms. In other words, the system will accept the obtained terms if the threshold reaches 0.5, even though their total is less than 5.

The threshold function is:

\[
\text{Threshold} =
\begin{cases} 
0.9, & \text{if } d \geq 5 \\ 
0.5, & \text{if } d < 5 
\end{cases}
\]
where $d$ is the total number of obtained terms.

\subsection{Optimization Module}

The primary goal of our proposed framework is to incorporate an optimization mechanism into the query expansion process and evaluate its effectiveness. After the hybrid expansion is performed, the terms pool is generated and the optimization model identifies the most suitable combination of terms for expansion.

The optimization model feeds these terms into the algorithm, with the fitness function at the core of the process. The fitness function's primary objective is to maximize the similarity score between the pool terms and the target query terms. In SAHM, we utilize Cosine similarity as the objective function.

\begin{figure}[t]
\centering
\includegraphics[width=0.7\textwidth]{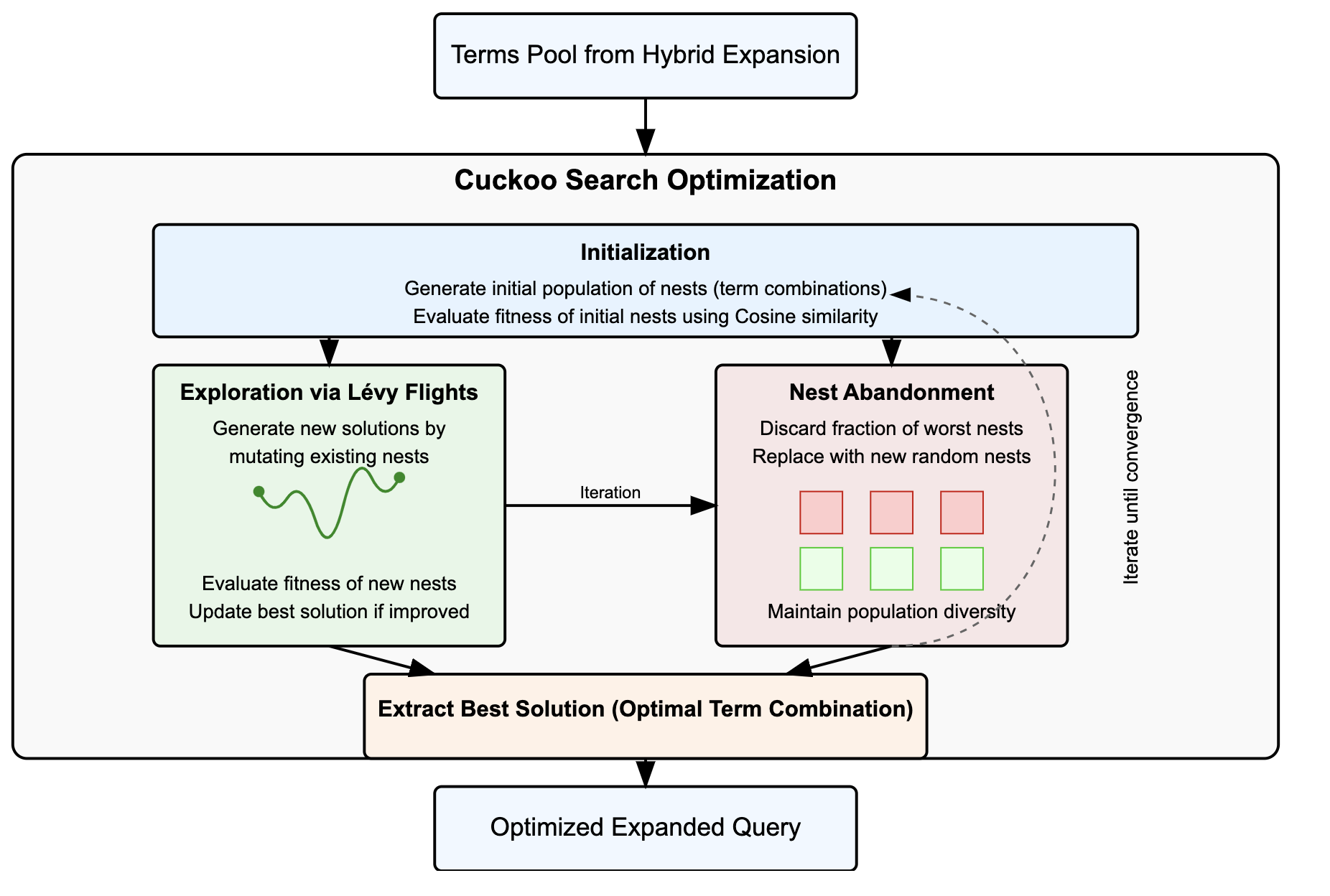}
\caption{Optimization Module Using Cuckoo Search Algorithm. %The figure illustrates the complete process flow from the initial terms pool through the Cuckoo Search optimization to the final expanded query. The optimization involves initialization of term combinations (nests), exploration via Lévy flights to generate new solutions, and nest abandonment to maintain diversity.
}
\label{fig:optimization-module}
\end{figure}

By leveraging AI optimization algorithms with Cosine similarity as the fitness function, SAHM identifies the optimal terms to expand the query automatically. The algorithm treats the candidate terms as a population and calculates the fitness score for each term based on its semantic closeness to the original query. This approach enables the algorithm to select and rank terms that maintain the original query's overall meaning while ensuring contextual accuracy. Consequently, the optimization algorithm enhances search results by avoiding irrelevant or misleading expansions and generating more effective query expansions.

As illustrated in Figure~\ref{fig:optimization-module}, our optimization process consists of several key components. For SAHM, we applied the Cuckoo Search algorithm, as previously presented in our initial experiment~\cite{ouropt}. Initially, we establish the algorithm's parameters and generate an initial population of nests, each representing a unique combination of terms. The fitness of each nest is then evaluated, and the best-performing nest, along with its fitness score, is recorded.

The optimization process is carried out iteratively, as shown in the left and right paths of Figure~\ref{fig:optimization-module}. Within each iteration, new nests are generated by applying Lévy flights to mutate the existing nests. The fitness of these new nests is calculated using the average cosine similarity, and the best nest is updated if a superior nest is found. To maintain diversity and avoid stagnation, a fraction of the underperforming nests is discarded and replaced with randomly generated nests, as depicted in the nest abandonment phase of our approach.

Throughout the optimization process, we continuously track the best solutions. The final solution is derived from the best-performing nest identified during the iterations. The detailed steps of this process are outlined in the algorithm presented in Algorithm~\ref{alg:cucko}.

% For SAHM, we applied the Cuckoo Search algorithm, as previously presented in our initial experiment~\cite{ouropt}. Initially, we establish the algorithm's parameters and generate an initial population of nests, each representing a unique combination of terms. The fitness of each nest is then evaluated, and the best-performing nest, along with its fitness score, is recorded.

% The optimization process is carried out iteratively. Within each iteration, new nests are generated by applying Lévy flights to mutate the existing nests. The fitness of these new nests is calculated using the average cosine similarity, and the best nest is updated if a superior nest is found. To maintain diversity and avoid stagnation, a fraction of the underperforming nests is discarded and replaced with randomly generated nests.

% Throughout the optimization process, we continuously track the best solutions. The final solution is derived from the best-performing nest identified during the iterations. The detailed steps of this process are outlined in the algorithm presented in Algorithm~\ref{alg:cuckoo}.

\begin{algorithm}
\caption{Cuckoo Search Algorithm}
\label{alg:cucko}
\begin{algorithmic}[1]
    \State Initialize population of host nests with random solutions
    \State Define the maximum number of iterations and other parameters
    \While{stopping criteria not met}
        \State \textbf{Generate new solutions (cuckoos) by Lévy flights:}
        \For{each cuckoo}
            \State Generate a new word combination $x_i$ by Lévy flights
            \State Evaluate the fitness (cosine similarity)
            \State Randomly choose a nest $j$ from the population
            \If{fitness($x_i$) > fitness($x_j$)}
                \State Replace $x_j$ with $x_i$
            \EndIf
        \EndFor
        \State \textbf{Abandon a fraction of worse nests and build new ones:}
        \State Rank the solutions and find the current best
        \For{each nest}
            \If{random.random() $<$ probability of abandonment}
                \State Replace the nest with a new random solution
            \EndIf
        \EndFor
        \State Keep the best solutions (or nests)
        \State Rank the solutions and update the best solution found so far
    \EndWhile
    \State \Return the best solution found
\end{algorithmic}
\end{algorithm}

%% file: experiments.tex
In this section, we present a comprehensive evaluation of SAHM using a diverse range of experimental tests. Our evaluation framework is designed to thoroughly assess SAHM's performance across multiple dimensions and benchmark it against current state-of-the-art approaches. We begin with a general assessment comparing the performance of original queries, expanded queries (our baseline), and optimized expanded queries. This establishes the fundamental effectiveness of our optimization approach. We then conduct detailed ablation tests to quantify the specific contributions of each component within our framework. To evaluate real-world applicability, we examine SAHM's impact on search engine results, with a focus on Google's platform. Finally, we benchmark SAHM against both large language models (LLMs) and existing Arabic and English query expansion methods to position our work within the broader research landscape.

\subsection{Experiment Setup}
The evaluation of our optimization-enhanced query expansion process was conducted using the AraQuery Arabic dataset, which we specifically created for this work~\cite{ouropt}. This dataset comprises 40 carefully selected queries, each mapped to 6 relevant documents, providing a robust foundation for our evaluation.

To simulate a realistic information retrieval system, we implemented a function that retrieves the most relevant documents for each query using TF-IDF vectorization and cosine similarity. The implementation begins by separating the textual content of the documents and queries from their identifiers. We then use the document texts to build a TF-IDF model, which effectively captures the importance of each term relative to the entire document collection. This same model is applied to the queries to ensure consistent representation in the same vector space. The function calculates the similarity between each query and every document using cosine similarity, measuring the directional alignment of the vectors. For each query, the similarity scores are sorted in descending order to identify the most relevant matches. A fixed number of the highest-scoring documents are selected and associated with their corresponding query. The final output is a mapping between each query and its top-ranked documents, effectively simulating the behavior of a production search engine retrieving results based on relevance.

To rigorously evaluate model performance, we employed precision and recall as primary metrics. Recall measures the completeness of the model's output, indicating how effectively the model retrieves all relevant documents from the dataset. Precision focuses on the quality of the results, assessing the model's accuracy in retrieving only relevant documents. The formulas for calculating precision and recall are shown in Equations \ref{eq:5} and \ref{eq:6}.

\begin{equation}\label{eq:5}
\small Recall = \frac{Number\;of\; Relevant\;Documents\; Retrieved} {Total\;Number \;of \;Relevant\; Documents}
\end{equation}

\begin{equation}\label{eq:6}
\small Precision = \frac{Number\;of\; Relevant\;Documents\; Retrieved} {Total\;Number \;of \;Documents\; Retrieved}
\end{equation}

We calculated precision for each query at the top retrieved documents to evaluate the model's ability to return highly relevant results. Additionally, with each query associated with 6 relevant documents, we calculated recall for the top 6 retrieved documents to assess the model's ability to retrieve all relevant results. To obtain a comprehensive view of system performance, we calculated the Mean Average Precision (MAP) and Mean Average Recall (MAR) by averaging the precision and recall scores across all queries in the dataset.

Furthermore, to evaluate the ranking performance of our work, we employed the Normalized Discounted Cumulative Gain (NDCG), as shown in Equation \ref{eq:7}.

\begin{equation}\label{eq:7}
NDCG_k = \frac{DCG_k}{IDCG_k}
\end{equation}

where,
\begin{equation}\label{eq:dcg}
DCG_k = \sum_{i=1}^{k} \frac{rel_i}{\log_2(i+1)}
\end{equation}

and 
\begin{equation}\label{eq:idcg}
IDCG_k = \sum_{i=1}^{k} \frac{rel_i^{\text{ideal}}}{\log_2(i+1)}
\end{equation}

In Equation~\ref{eq:dcg}, \(rel_i\) represents the relevance score of the document at rank \(i\). The denominator \(\log_2(i+1)\) applies a discount to the relevance score based on position, reflecting the reduced likelihood of users examining lower-ranked results. In Equation \ref{eq:idcg}, \(rel_i^{\text{ideal}}\) represents the relevance scores arranged in the optimal order. The NDCG at position \(k\) (\(NDCG_k\)) is computed as the ratio of Discounted Cumulative Gain (\(DCG_k\)) to Ideal Discounted Cumulative Gain (\(IDCG_k\)), ensuring that the ranking is properly normalized across queries of varying difficulty.

\subsection{General Assessment}
In this assessment, we evaluate the fundamental effectiveness of our optimization approach by comparing three key configurations: original queries, expanded queries (serving as our baseline), and optimized expanded queries. This comparison establishes the incremental value contributed by each processing stage in our framework.

\begin{table}
\caption{Summary of the Mean Average Precision, Mean Average Recall, and Mean Average Normalized Discounted Cumulative Gain for Original, Expanded, and Optimized Expanded Queries for the Retrieved Documents}
\label{results}
\begin{tabular}{llll}
\toprule
\textbf{Test Case} & \textbf{MAP} & \textbf{MAR} & \textbf{NDCG} \\
\midrule
Baseline (Original queries) & 89\% & 85\% & 97\% \\
Baseline (Expanded queries) & 95\% & 90\% & 97\% \\
Optimized expanded queries & 97.5\% & 93\% & 99\% \\
\bottomrule
\end{tabular}
\end{table}

Table~\ref{results} summarizes the MAP, MAR, and NDCG metrics for original queries, expanded queries, and optimized expanded queries. The results clearly demonstrate the progressive effectiveness of our approach. The original queries performed reasonably well, achieving a MAP of 89\% and a MAR of 85\%, establishing a strong baseline. However, there remained significant room for improvement. 

When we applied expansion to these queries using cosine similarity on individual query terms (without considering query context), performance improved substantially. The expanded queries achieved a MAP of 95\% and a MAR of 90\%, representing increases of 6 and 5 percentage points respectively. This improvement highlights the value of query expansion in enhancing both retrieval quality and coverage.

The most significant gains, however, were observed with our optimized expanded queries, which achieved the highest performance across all metrics: a MAP of 97.5\%, a MAR of 93\%, and an NDCG of 99\%. These results represent improvements of 8.5 and 8 percentage points in MAP and MAR respectively compared to the original queries, and 2.5 and 3 percentage points compared to the non-optimized expanded queries. The NDCG improvement from 97\% to 99\% further demonstrates the optimization's ability to improve not just retrieval but also the critical ranking of results.

These findings conclusively demonstrate that the combination of query expansion with our optimization technique yields superior performance across all evaluation metrics, making it highly effective for enhancing Arabic information retrieval systems.

\subsection{Ablation Test}
To understand the specific contributions of each component within our framework, we conducted a comprehensive ablation study. This analysis isolates the impact of individual modules by systematically removing them from the complete system and measuring the resulting performance changes.

\begin{figure*}
\centering
\includegraphics[width=\textwidth]{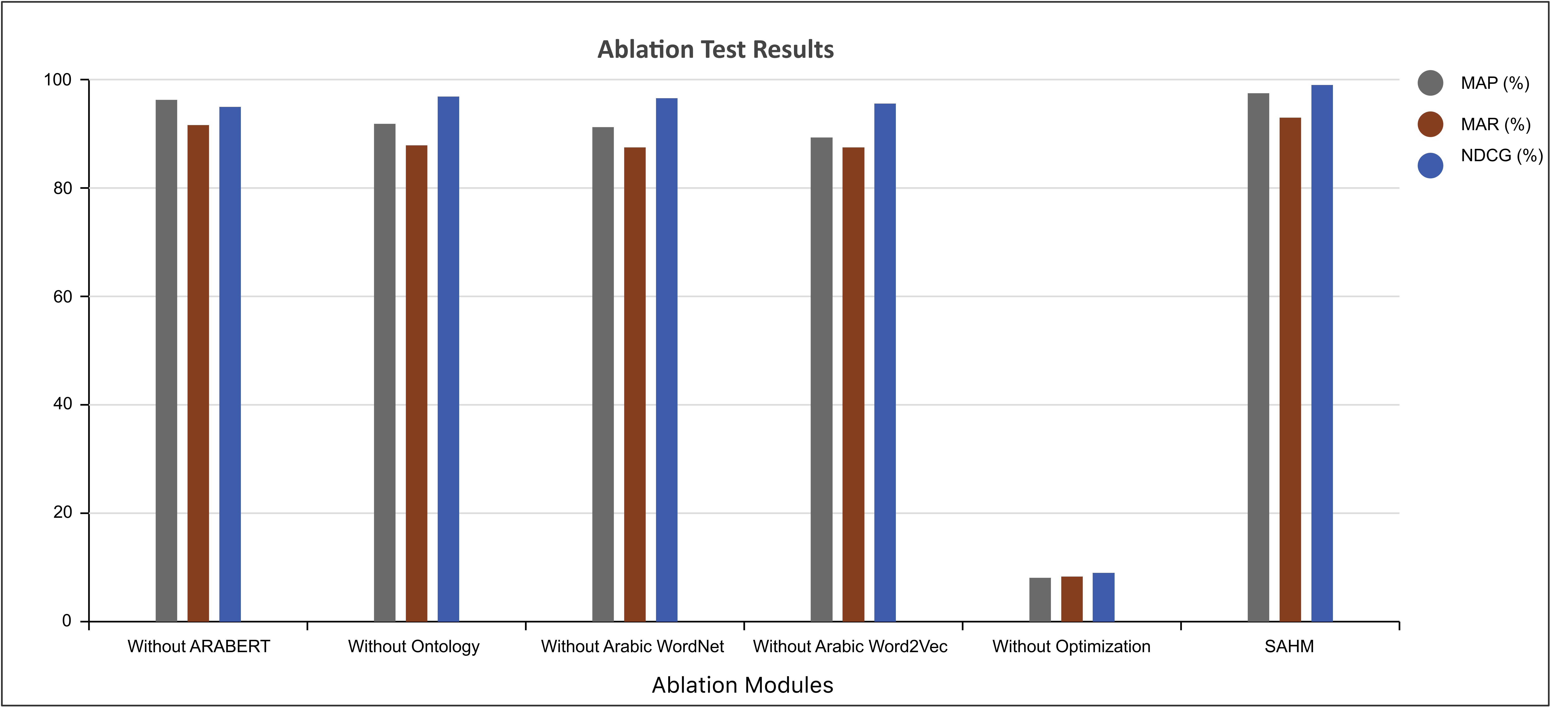}
\caption{Mean Average Precision, Mean Average Recall and Mean Average Normalized Discounted Cumulative Gain of Ablation Test}
\label{ablation results}
\end{figure*}

Figure~\ref{ablation results} provides a detailed analysis of MAP, MAR, and NDCG metrics from various ablation tests performed on each module. The results clearly demonstrate how the exclusion of specific components affects the model's overall performance. The test cases examined include scenarios such as the absence of important words extraction, ontology expansion, Arabic Wordnet expansion, and Arabic Word2vec expansion, alongside the critical impact of the optimization component.

When all modules are retained, the model achieves an impressive MAP of 96.9\% and a MAR of 92\%. When vital word extraction is omitted, the MAP slightly decreases to 96.25\% with a MAR of 91.6\%, indicating that while this feature plays an important role, the system maintains robust performance even in its absence. The removal of ontology expansion results in a more noticeable performance drop, with MAP decreasing to 91.8\% and MAR to 87.9\%. Similarly, when Arabic Wordnet expansion is excluded, performance degrades to a MAP of 91.2\% and a MAR of 87.5\%. The absence of Arabic Word2vec expansion causes the MAP to fall further to 89.3\% while MAR remains at 87.5\%.

All these configurations maintained good NDCG scores, indicating that they still preserve acceptable ranking quality despite reductions in precision and recall. However, the most dramatic impact is observed when the optimization component is removed. In this case, performance collapses dramatically, with MAP plummeting to just 8.1\%, MAR to 8.3\%, and NDCG to 9\%. This precipitous decline is due to the overwhelming number of terms in the unfiltered terms pool, which without optimization, creates excessive noise in the query.

These results collectively demonstrate the essential nature of each module in ensuring the model's effectiveness, with the optimization component proving absolutely critical for achieving good performance. This highlights the success of our integrated approach in effectively managing the complex task of Arabic query expansion.

\begin{figure*}
\centering
\includegraphics[width=\textwidth]{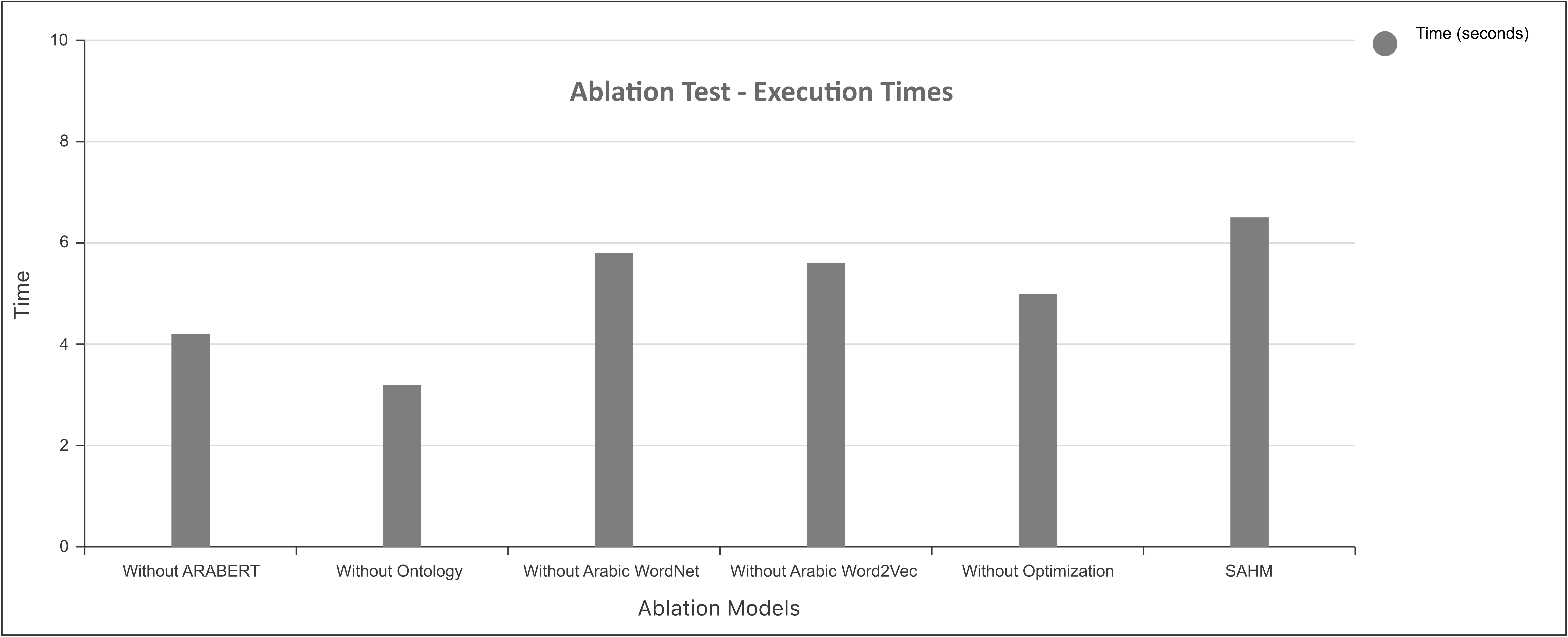}
\caption{Execution Time of the Ablation Test}
\label{ablation time results}
\end{figure*}

Beyond accuracy metrics, we also evaluated the computational efficiency of each configuration based on processing time, as illustrated in Figure~\ref{ablation time results}. The execution time analysis reveals important practical considerations regarding the performance-efficiency tradeoff of each component.

The complete SAHM framework had the longest execution time at 6.5 seconds, which is expected given that it incorporates multiple expansion techniques and optimization processes. Removing ARABERT reduced execution time to 4.2 seconds, indicating that while it enhances query understanding, it also introduces significant processing overhead. The configuration without ontology-based expansion was the fastest at 3.2 seconds, yet its removal led to a clear drop in retrieval performance, demonstrating its value despite being computationally lightweight.

The WordNet and Word2Vec expansion components showed similar processing times (5.8 and 5.6 seconds, respectively), suggesting they contribute roughly equally to the computational load. Perhaps most notably, removing the optimization component saved only about 1.5 seconds in processing time, yet caused a catastrophic decline in accuracy metrics. This demonstrates that the optimization component delivers exceptional value relative to its computational cost.

In summary, while omitting certain components can reduce processing time, these gains come at a substantial cost to retrieval performance. The modest increase in execution time for the complete SAHM framework represents a worthwhile investment given the significant improvements in precision, recall, and ranking quality, making our integrated approach the most effective solution for Arabic query expansion.

\subsection{Search Engines Performance}
To evaluate SAHM's practical impact in real-world search scenarios, we conducted a comparative analysis using Google's search engine. This experiment assessed how our expansion techniques could enhance the performance of an industry-leading search platform when handling Arabic queries.

\begin{figure*}
\centering
\includegraphics[width=\textwidth]{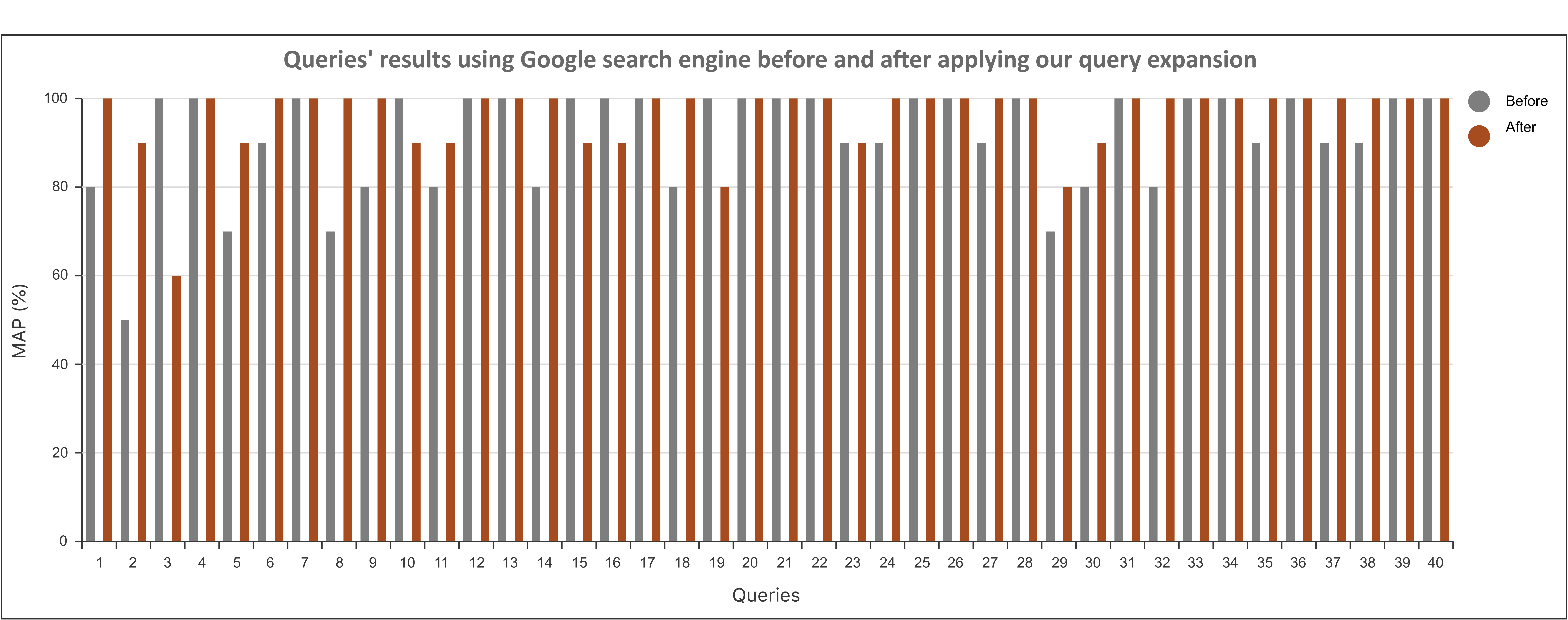}
\caption{Mean Average Precision of the Queries Before and After Expansion on Google}
\label{Google results1}
\end{figure*}

The process began by executing searches on Google with the 40 queries from our AraQuery dataset. We then expanded these queries using SAHM and performed identical searches with the expanded versions. For each query variant, we analyzed the top-10 results to determine the effectiveness of our approach in improving search quality.

Figure~\ref{Google results1} illustrates the precision of the top-10 results when searching on Google before and after applying SAHM expansion. The results demonstrate substantial improvements for most queries. For example, Query2 showed a dramatic improvement from a MAP of 50\% before expansion to 90\% after expansion. Even more impressive, Query15 achieved a MAP of 90\% after expansion, compared to just 10\% before expansion. These significant gains highlight SAHM's ability to dramatically improve underperforming queries.

Importantly, our expansion technique also maintained or enhanced performance for queries that already performed well. Queries such as Query4, Query7, and Query12 preserved their high MAP scores after expansion, demonstrating that SAHM can recognize when queries are already effective and avoid introducing noise.

We observed that in a small number of cases, expansion had a negative impact on results. For instance, in Query3, the MAP dropped from 100\% to 60\%, and for Query19, the MAP decreased slightly to 80\%. These cases indicate that additional terms can occasionally cause query drift, affecting results negatively. This suggests an opportunity for future refinement of the expansion process for certain query types.

Despite these isolated cases, SAHM significantly enhanced the overall performance of the queries, increasing the average MAP from 80.9\% to 90.6\% across all 40 test queries. This 9.7-percentage-point improvement demonstrates that our expansion framework can have a substantial positive impact on real-world search engine performance for Arabic queries.

\subsection{SAHM VS. LLMs}
Large Language Models (LLMs) have revolutionized many natural language processing tasks. However, since existing LLMs are primarily developed using English corpora, they often underperform in handling certain aspects of Arabic NLP. In this section, we present a rigorous comparison between SAHM and widely used LLMs—including ChatGPT, GPT-4, Gemini, Llama, and Claude 3.5 Sonnet—to demonstrate SAHM's specific advantages for Arabic query expansion.

\begin{table}
\centering
\caption{Summary of the Mean Average Precision, Mean Average Recall and Mean Average Normalized Discounted Cumulative Gain for our Optimized Expanded Queries and Expanded Queries Generated by LLMs for the Retrieved Documents}
\label{LLM-results}
\begin{tabular}{llll}
\toprule
\textbf{Model} & \textbf{MAP} & \textbf{MAR} & \textbf{NDCG} \\
\midrule
ChatGPT & 94.3\% & 90.4\% & 97.4\% \\
GPT-4 & 94.3\% & 88.7\% & 97.2\% \\
Gemini & 94.3\% & 89.5\% & 97\% \\
Llama & 93\% & 90.4\% & 96.8\% \\
Claude 3.5 Sonnet & 95\% & 90.4\% & 97\% \\
\textbf{SAHM} & \textbf{97.5\%} & \textbf{93\%} & \textbf{99\%} \\
\bottomrule
\end{tabular}
\end{table}

\begin{figure*}
\centering
\includegraphics[width=\textwidth]{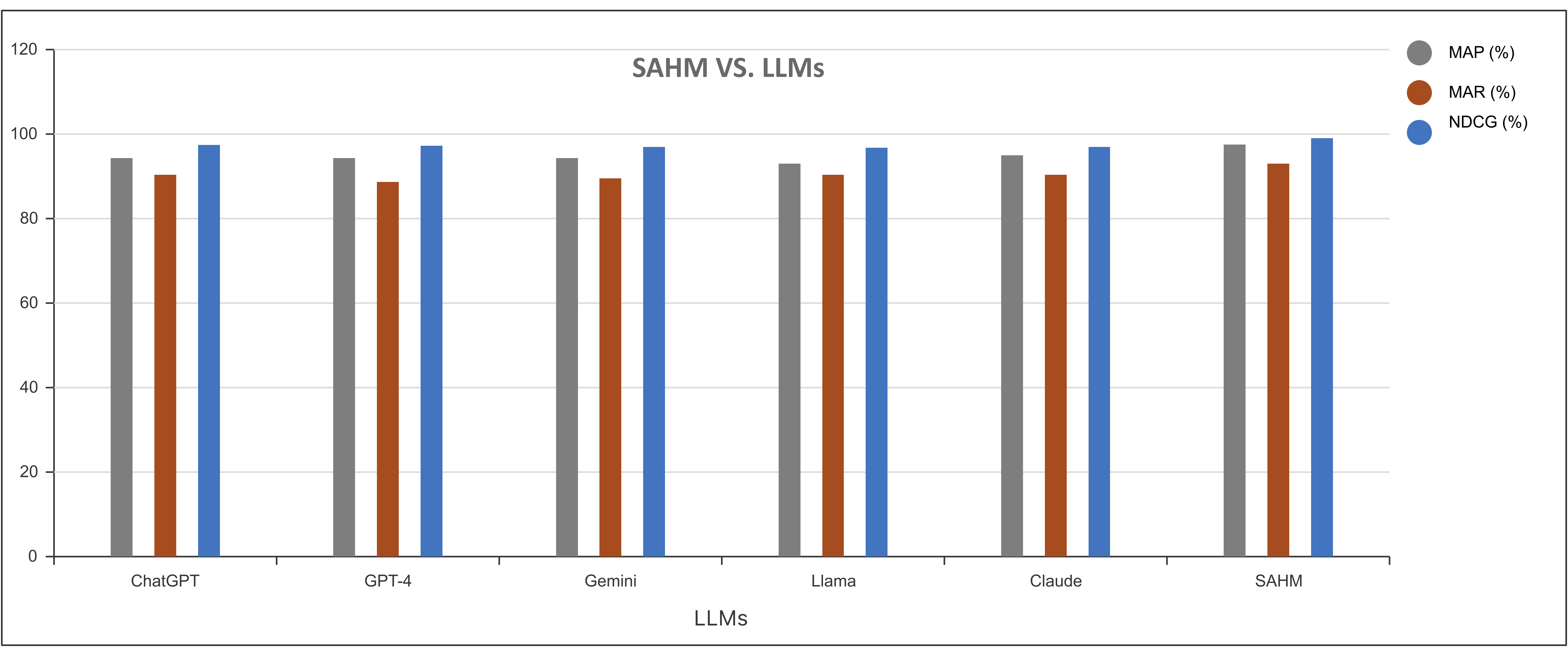}
\caption{Benchmarking Against Large Language Models}
\label{LLM results}
\end{figure*}

Table~\ref{LLM-results} presents a comprehensive comparison of MAP, MAR, and NDCG for our optimized expanded queries and those generated by various LLMs. The results clearly demonstrate that SAHM outperforms all tested LLMs across all evaluation metrics, as visualized in Figure~\ref{LLM results}.

ChatGPT, GPT-4, and Gemini all achieve an identical MAP of 94.3\%, showing remarkably consistent precision performance. However, their MAR scores vary (90.4\%, 88.7\%, and 89.5\%, respectively), indicating differences in their ability to retrieve all relevant documents. Llama achieves a slightly lower MAP of 93\%, but matches ChatGPT's MAR of 90.4\%. Claude 3.5 Sonnet delivers the strongest performance among the LLMs, with a MAP of 95\% and an MAR of 90.4\%.

Despite the impressive capabilities of these state-of-the-art language models, SAHM surpasses them all with a MAP of 97.5\% and an MAR of 93\%. This represents improvements of 2.5 percentage points in MAP and 2.6 percentage points in MAR over even the best-performing LLM (Claude 3.5 Sonnet). For ranking quality, most models demonstrated excellent performance with high NDCG scores, but SAHM again achieved the highest ranking score with an NDCG of 99\%.

These results conclusively demonstrate SAHM's superior effectiveness for Arabic query expansion and information retrieval compared to general-purpose LLMs. This advantage likely stems from SAHM's specialized design for Arabic language processing and its integration of linguistic resources specifically tailored to Arabic's unique characteristics—advantages that even the most advanced general-purpose LLMs cannot fully match.

\subsection{SAHM VS. Existing Works}
In this section, we benchmark SAHM against both Arabic-specific query expansion approaches and state-of-the-art frameworks designed for multiple languages. This comprehensive comparison demonstrates SAHM's superior performance across various metrics and highlights its significant contribution to Arabic information retrieval. Our evaluation focuses on precision, recall, and ranking quality to provide a holistic assessment of each system's capabilities in real-world search scenarios.

%%Arabic%%%%%%
We chose to compare our work to ~\cite{1} for several reasons. First, they specifically addressed Arabic query expansion, which aligns with SAHM's primary focus. Second, they also applied optimization techniques in term selection, making their methodology conceptually comparable to ours. Additionally, they used a dataset of 40 queries, which is relatively similar in scale to our evaluation approach. Since their original dataset is not publicly available, we reproduced their framework and tested it using our AraQuery dataset to ensure a fair comparison.

%%English%%%%%%
Furthermore, we evaluated SAHM against state-of-the-art frameworks: Okapi-BM25 and i-Dataquest. These systems represent current best practices in information retrieval and query expansion, allowing us to assess SAHM's performance against established benchmarks widely used in commercial and academic settings.

\begin{table}
\caption{Benchmarking Against Related Work}
\label{related results}
\centering
\begin{tabular}{llll}
\toprule
\textbf{Test Case} & \textbf{MAP} & \textbf{MAR} & \textbf{NDCG} \\
\midrule
\cite{1} & 90.6\% & 85\% & 94\% \\
Okapi-BM25 & 94\% & 87\% & 91\% \\
i-Dataquest & 93.7\% & 88\% & 94.8\% \\
\textbf{SAHM} & \textbf{97.5\%} & \textbf{93\%} & \textbf{99\%} \\
\bottomrule
\end{tabular}
\end{table}

Table~\ref{related results} presents the comparative results of SAHM against the Arabic baseline framework and state-of-the-art models. The evaluation demonstrates that SAHM consistently outperforms the baseline method~\cite{1}, Okapi-BM25, and i-Dataquest across all key performance metrics. Specifically, SAHM achieves the highest MAP of 97.5\%, indicating superior precision in ranking relevant documents compared to the baseline (90.6\%), Okapi-BM25 (94\%), and i-Dataquest (93.7\%). 

Similarly, in terms of MAR, SAHM attains 93\%, outperforming the baseline (85\%), Okapi-BM25 (87\%), and i-Dataquest (88\%), demonstrating its ability to retrieve a more significant proportion of relevant documents. Furthermore, NDCG, which evaluates the ranking effectiveness of retrieved documents, is highest for SAHM at 99\%, compared to the baseline (94\%), Okapi-BM25 (91\%), and i-Dataquest (94.8\%), confirming that our ranking mechanism is the most effective.

\begin{figure*}
\centering
\includegraphics[width=\textwidth]{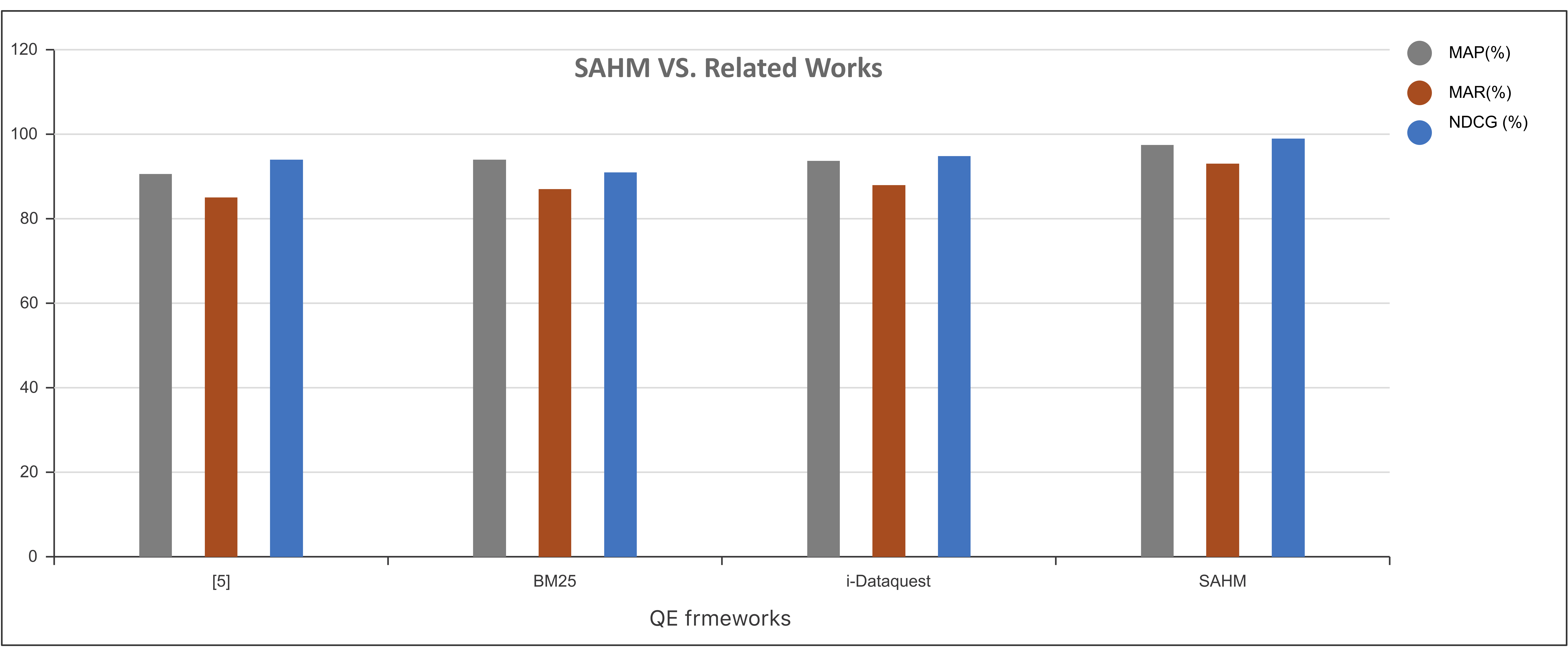}
\caption{Benchmarking Against Related Work}
\label{works results}
\end{figure*}

As illustrated in Figure~\ref{works results}, these results indicate that SAHM achieves the best balance between precision, recall, and ranking quality, establishing it as the most effective Arabic query expansion framework among all evaluated methods. SAHM's performance gains are particularly noteworthy in the Arabic language context, where resource limitations and linguistic complexities have historically posed significant challenges for information retrieval systems.

%% file: references.bib
@article{1,
	author = {ALMarwi, Hiba and Ghurab, Mossa and Al-Baltah, Ibrahim},
	Da = {2020/06/29},
	Doi = {10.1186/s40537-020-00310-z},
	Id = {ALMarwi2020},
	Isbn = {2196-1115},
	Journal = {Journal of Big Data},
	Number = {1},
	Pages = {39},
	Title = {A hybrid semantic query expansion approach for Arabic information retrieval},
	Ty = {JOUR},
	Url = {https://doi.org/10.1186/s40537-020-00310-z},
	Volume = {7},
	Year = {2020}}

@article{2,
author = "Ensaf Hussein Mohamed and Eyad Mohamed Shokry",
title = "QSST: A Quranic Semantic Search Tool based on word embedding",
journal = "Journal of King Saud University - Computer and Information Sciences",
year = "2020",
issn = "1319-1578",
doi = "https://doi.org/10.1016/j.jksuci.2020.01.004"
}

@article{3,
title = "Semantic query for Quranic ontology",
journal = "Journal of King Saud University - Computer and Information Sciences",
year = "2019",
issn = "1319-1578",
author = "Faiza Beirade and Hamid Azzoune and D. Eddine Zegour"
}

@article{4,
author = {Rahaman Wahab Sait, Abdul and Alkhurayyif, Yazeed},
year = {2023},
month = {07},
pages = {69131 - 69143},
title = {Developing an Open Domain Arabic Question Answering System Using a Deep Learning Technique},
volume = {11},
journal = {IEEE Access},
doi = {10.1109/ACCESS.2023.3292190}
}

@article{5,
title = {Information retrieval from scientific abstract and citation databases: A query-by-documents approach based on Monte-Carlo sampling},
journal = {Expert Systems with Applications},
volume = {199},
pages = {116967},
year = {2022},
issn = {0957-4174},
doi = {https://doi.org/10.1016/j.eswa.2022.116967},
url = {https://www.sciencedirect.com/science/article/pii/S0957417422003931},
author = {Fabian Lechtenberg and Javier Farreres and Aldwin-Lois Galvan-Cara and Ana Somoza-Tornos and Antonio Espuña and Moisès Graells}
}

@inproceedings{7,
author = {Almarsoomi, Faaza and O'Shea, James and Bandar, Zuhair and Crockett, Keeley},
year = {2013},
month = {10},
pages = {504-509},
title = {AWSS: An Algorithm for Measuring Arabic Word Semantic Similarity},
doi = {10.1109/SMC.2013.92}
}

@Article{8,
AUTHOR = {Allahim, Azzah and Cherif, Asma},
TITLE = {Advancing Arabic Word Embeddings: A Multi-Corpora Approach with Optimized Hyperparameters and Custom Evaluation},
JOURNAL = {Applied Sciences},
VOLUME = {14},
YEAR = {2024},
NUMBER = {23},
ARTICLE-NUMBER = {11104},
URL = {https://www.mdpi.com/2076-3417/14/23/11104},
ISSN = {2076-3417},
DOI = {10.3390/app142311104}
}

@article{9,
title = "Training Neural Language Models with SPARQL queries for Semi-Automatic Semantic Mapping",
journal = "Procedia Computer Science",
volume = "137",
pages = "187 - 198",
year = "2018",
note = "Proceedings of the 14th International Conference on Semantic Systems 10th – 13th of September 2018 Vienna, Austria",
issn = "1877-0509",
doi = "https://doi.org/10.1016/j.procs.2018.09.018",
url = "http://www.sciencedirect.com/science/article/pii/S1877050918316235",
author = "Giuseppe Futia and Antonio Vetro and Alessio Melandri and Juan Carlos [De Martin]"
}

@article{10,
title = "Real-time personalized twitter search based on semantic expansion and quality model",
journal = "Neurocomputing",
volume = "254",
pages = "13 - 21",
year = "2017",
note = "Recent Advances in Semantic Computing and Personalization",
issn = "0925-2312",
doi = "https://doi.org/10.1016/j.neucom.2016.10.082",
url = "http://www.sciencedirect.com/science/article/pii/S0925231217304034",
author = "Xiang Zhu and Jiuming Huang and Bin Zhou and Aiping Li and Yan Jia"
}

@article{11,
title = {A query expansion method based on topic modeling and DBpedia features},
journal = {International Journal of Information Management Data Insights},
volume = {1},
number = {2},
pages = {100043},
year = {2021},
issn = {2667-0968},
doi = {https://doi.org/10.1016/j.jjimei.2021.100043},
url = {https://www.sciencedirect.com/science/article/pii/S2667096821000367},
author = {Sarah Dahir and Abderrahim El Qadi}
}

@article{12,
author = {El Ghali, Btihal and ElQadi, Abderrahim},
year = {2017},
month = {03},
pages = {751-762},
title = {Context-aware query expansion method using Language Models and Latent Semantic Analyses},
volume = {50},
journal = {Knowledge and Information Systems},
doi = {10.1007/s10115-016-0952-x}
}

@article{13,
author = {Verma, Vijay and Aggarwal, Rajesh},
year = {2020},
month = {12},
pages = {},
title = {A comparative analysis of similarity measures akin to the Jaccard index in collaborative recommendations: empirical and theoretical perspective},
volume = {10},
journal = {Social Network Analysis and Mining},
doi = {10.1007/s13278-020-00660-9}
}

@article{14,
author = {Zhang, Xiaoyan and Meng, Xiangfu and Sun, Jinguang and Zhang, Quangui and Li, Pan},
year = {2019},
month = {09},
pages = {1-1},
title = {An Efficient Top-k Spatial Keyword Typicality and Semantic Query},
volume = {PP},
journal = {IEEE Access},
doi = {10.1109/ACCESS.2019.2941760}
}

@article{15,
author = {Gomaa, Wael and Fahmy, Aly},
year = {2013},
month = {04},
pages = {},
title = {A Survey of Text Similarity Approaches},
volume = {68},
journal = {international journal of Computer Applications},
doi = {10.5120/11638-7118}
}

@misc{17, title={Arabic to English translation sentences}, url={https://www.kaggle.com/datasets/samirmoustafa/arabic-to-english-translation-sentences/data}, journal={Kaggle}, author={Samir}, year={2020}, month={Jan}}

@inproceedings{18,
author = {Zighelnic, Liron and Kurland, Oren},
title = {Query-drift prevention for robust query expansion},
year = {2008},
isbn = {9781605581644},
publisher = {Association for Computing Machinery},
address = {New York, NY, USA},
url = {https://doi.org/10.1145/1390334.1390524},
doi = {10.1145/1390334.1390524},
booktitle = {Proceedings of the 31st Annual International ACM SIGIR Conference on Research and Development in Information Retrieval},
pages = {825–826},
numpages = {2},
location = {Singapore, Singapore},
series = {SIGIR '08}
}

@inproceedings{19,
    title = "{A}ra{BERT}: Transformer-based Model for {A}rabic Language Understanding",
    author = "Antoun, Wissam  and
      Baly, Fady  and
      Hajj, Hazem",
    editor = "Al-Khalifa, Hend  and
      Magdy, Walid  and
      Darwish, Kareem  and
      Elsayed, Tamer  and
      Mubarak, Hamdy",
    booktitle = "Proceedings of the 4th Workshop on Open-Source Arabic Corpora and Processing Tools, with a Shared Task on Offensive Language Detection",
    month = may,
    year = "2020",
    address = "Marseille, France",
    publisher = "European Language Resource Association",
    url = "https://aclanthology.org/2020.osact-1.2/",
    pages = "9--15",
    language = "eng",
    ISBN = "979-10-95546-51-1"
}

@inproceedings{20,
    title = "Neural {A}rabic Question Answering",
    author = "Mozannar, Hussein  and
      Maamary, Elie  and
      El Hajal, Karl  and
      Hajj, Hazem",
    booktitle = "Proceedings of the Fourth Arabic Natural Language Processing Workshop",
    month = aug,
    year = "2019",
    address = "Florence, Italy",
    publisher = "Association for Computational Linguistics",
    url = "https://www.aclweb.org/anthology/W19-4612",
    doi = "10.18653/v1/W19-4612",
    pages = "108--118",
}

@InProceedings{21,
author="Guha, Ramanathan
and McCool, Rob
and Fikes, Richard",
editor="McIlraith, Sheila A.
and Plexousakis, Dimitris
and van Harmelen, Frank",
title="Contexts for the Semantic Web",
booktitle="The Semantic Web -- ISWC 2004",
year="2004",
publisher="Springer Berlin Heidelberg",
address="Berlin, Heidelberg",
pages="32--46",
isbn="978-3-540-30475-3"
}

@article{22,
title = {Searching in Cooperative Patent Classification: Comparison between keyword and concept-based search},
journal = {Advanced Engineering Informatics},
volume = {27},
number = {3},
pages = {335-345},
year = {2013},
issn = {1474-0346},
doi = {https://doi.org/10.1016/j.aei.2013.02.002},
url = {https://www.sciencedirect.com/science/article/pii/S1474034613000219},
author = {Tiziano Montecchi and Davide Russo and Ying Liu}
}

@article{23,
title = {Improving query expansion using pseudo-relevant web knowledge for information retrieval},
journal = {Pattern Recognition Letters},
volume = {158},
pages = {148-156},
year = {2022},
issn = {0167-8655},
doi = {https://doi.org/10.1016/j.patrec.2022.04.013},
url = {https://www.sciencedirect.com/science/article/pii/S0167865522001088},
author = {Hiteshwar Kumar Azad and Akshay Deepak and Chinmay Chakraborty and Kumar Abhishek}
}

@article{24,
title = "Cross-Domain Semantic Web Model for Understanding Multilingual Natural Language Queries: English/Arabic Health/Food Domain Use Case",
journal = "Procedia Computer Science",
volume = "83",
pages = "607 - 614",
year = "2016",
note = "The 7th International Conference on Ambient Systems, Networks and Technologies (ANT 2016) / The 6th International Conference on Sustainable Energy Information Technology (SEIT-2016) / Affiliated Workshops",
issn = "1877-0509",
doi = "https://doi.org/10.1016/j.procs.2016.04.138",
author = "Ahmed Al-Nazer and Saeed Albukhitan and Tarek Helmy"
}

@INPROCEEDINGS{25,
  author={Allahim, Azzah and Cherif, Asma and Imine, Abdessamad},
  booktitle={2021 IEEE/ACS 18th International Conference on Computer Systems and Applications (AICCSA)}, 
  title={A Hybrid Approach for Optimizing Arabic Semantic Query Expansion}, 
  year={2021},
  volume={},
  number={},
  pages={1-8},
  doi={10.1109/AICCSA53542.2021.9686890}}

@article{26,
title = {Query expansion techniques for information retrieval: A survey},
journal = {Information Processing \& Management},
volume = {56},
number = {5},
pages = {1698-1735},
year = {2019},
issn = {0306-4573},
doi = {https://doi.org/10.1016/j.ipm.2019.05.009},
url = {https://www.sciencedirect.com/science/article/pii/S0306457318305466},
author = {Hiteshwar Kumar Azad and Akshay Deepak}
}

@ARTICLE{ourServey,
  title    = "Semantic approaches for query expansion: taxonomy, challenges,
              and future research directions",
  author   = "Allahim, Azzah and Cherif, Asma and Imine, Abdessamad",
  journal  = "PeerJ Comput. Sci.",
  volume   =  11,
  pages    = "e2664",
  month    =  mar,
  year     =  2025,
  language = "en"
}

@InProceedings{ouropt,
author="Allahim, Azzah
and Cherif, Asma",
editor="Barhamgi, Mahmoud
and Wang, Hua
and Wang, Xin
and A{\"i}meur, Esma
and Mrissa, Michael
and Chikhaoui, Belkacem
and Boukadi, Khouloud
and Grati, Rima
and Maamar, Zakaria",
title="Leveraging Optimization Techniques for Effective Arabic Query Expansion",
booktitle="Web Information Systems Engineering -- WISE 2024 PhD Symposium, Demos and Workshops",
year="2025",
publisher="Springer Nature Singapore",
address="Singapore",
pages="148--158",
isbn="978-981-96-1483-7"
}

@misc{mt15,
  doi = {10.48550/ARXIV.1409.0473},
  url = {https://arxiv.org/abs/1409.0473},
  author = {Bahdanau, Dzmitry and Cho, Kyunghyun and Bengio, Yoshua},
  title = {Neural Machine Translation by Jointly Learning to Align and Translate},
  publisher = {arXiv},
  year = {2014}}

@article{71,
  author       = {Jacob Devlin and
                  Ming{-}Wei Chang and
                  Kenton Lee and
                  Kristina Toutanova},
  title        = {{BERT:} Pre-training of Deep Bidirectional Transformers for Language
                  Understanding},
  journal      = {CoRR},
  year         = {2018}
}
